\documentclass{article}

\usepackage{microtype}
\usepackage{graphicx}
\usepackage{subcaption}
\usepackage{booktabs}
\usepackage{multirow}
\usepackage{array}
\usepackage{tikz}
\usepackage{tcolorbox}

\usepackage{hyperref}

\usepackage[preprint]{icml2027}

\usepackage{enumitem}
\usepackage{amsmath}
\usepackage{amssymb}
\usepackage{mathtools}
\usepackage{amsthm}
\makeatletter
\def\addcontentsline#1#2#3{\addtocontents{#1}{\protect\contentsline{#2}{#3}{\thepage}{\@currentHref}}}
\makeatother
\usepackage{titletoc}
\usepackage{placeins}

\usepackage[capitalize,noabbrev]{cleveref}
\crefname{apptable}{Table}{Tables}\Crefname{apptable}{Table}{Tables}
\crefname{appfigure}{Figure}{Figures}\Crefname{appfigure}{Figure}{Figures}

\theoremstyle{plain}

\theoremstyle{definition}

\theoremstyle{remark}

\usepackage[textsize=tiny]{todonotes}

\newcommand{\aliedit}[1]{\textcolor{green!50!black}{#1}}

\newcommand{\Old}{\textsc{Old}}
\newcommand{\Fresh}{\textsc{Fresh}}
\newcommand{\Stale}{\textsc{Stale}}
\newcommand{\Swap}{\textsc{Swap}}
\newcommand{\Last}{\textsc{Last}}
\newcommand{\LastTwo}{\textsc{Last-2}}
\newcommand{\SysLast}{\textsc{Sys+Last}}
\newcommand{\SysOnly}{\textsc{Sys}}
\newtcolorbox{findingbox}{colback=blue!4,colframe=blue!40!black,boxrule=0.5pt,arc=1pt,
  left=4pt,right=4pt,top=2pt,bottom=2pt,boxsep=1pt,before skip=6pt,after skip=6pt}

\icmltitlerunning{Stale KV Caches Weaken Live Security Interventions}

\begin{document}

\twocolumn[
  \icmltitle{
    Stale Cache Weakens Live Safety Interventions}

  \icmlsetsymbol{equal}{*}

  \begin{icmlauthorlist}
    \icmlauthor{Ali Al-Lawati}{yyy}
    \icmlauthor{Md Toufikuzzaman}{yyy}
    \icmlauthor{Minhua Lin}{yyy}
    \icmlauthor{Jason Lucas}{zzz}
    \icmlauthor{Suhang Wang}{yyy}
    \icmlauthor{Dongwon Lee}{yyy}

  \end{icmlauthorlist}

\icmlaffiliation{yyy}{The Pennsylvania State University, University Park, PA, USA}
\icmlaffiliation{zzz}{University of Colorado, Boulder, CA, USA}
\icmlcorrespondingauthor{Ali Al-Lawati}{aha112@psu.edu}

  \icmlkeywords{LLM safety, KV cache, model updates, security interventions, kill switch, reinforcement learning}

  \vskip 0.3in
]

\printAffiliationsAndNotice{}
\makeatletter\gdef\@icmltitlerunning{Stale Cache Weakens Live Safety Interventions}\makeatother

\begin{abstract}
When the backbone of LLM agents is updated, the existing cache becomes \emph{stale}, i.e. was computed by a model version with older weights. To recompute the cache from history with the new weights can be costly, especially in large multi-agent systems. Yet reusing existing cache may have implications on safety, which to our knowledge has not been systematically investigated. This work considers two potential safety risks: (\textbf{R1}) whether stale cache introduces emergent safety vulnerabilities, and (\textbf{R2}) whether new safety interventions introduced in the updated models take effect. For the latter, we consider four safety interventions and a kill switch (an update that must stop the agent's output immediately, even mid-answer).
We find that while stale cache shows no evidence of introducing emergent safety vulnerabilities, it routinely fails to apply new safety intervention. Finetuned interventions fail in 18\% of interventions with stale cache compared with 3\% after a full recomputation. Under RL, a kill switch that arrives mid-answer is ignored in 94--100\% of cases on 11 of the 12 models despite no failures with a full recomputation. We also find that the cache mostly recovers itself, and that recomputing only the last turn, i.e., 5--42\% of the prompt, lowers the failure rate of finetuned interventions from 18\% to 4\% and RL interventions from 25\% to 5\%.
\end{abstract}

\section{Introduction}
As LLM agents are increasingly integrated into our sociotechnical systems with autonomous privileges, they are entrusted with longer tasks without supervision~\cite{kwa2025longtasks}.
For example, GPT-6.3 Astra routinely runs on a single task for longer than 24 hours~\cite{openai2026astra63}. Moreover, its been documented that fleets of agents have autonomously collaborated on a single coding project or to prove a math theorem for up to a month ~\cite{lin2026scalingagents,liu2026seekmath}. In bot social networks, agents interact independently with other agents with no predefined time limit~\cite{allawati2026moderationinterrogationuncoveringconcealed}. 
As such, it becomes critical to update the underlying backbones of LLM agents mid-task to apply safety patches or alignment updates without interrupting execution~\cite{peng2024rapidresponse,arif2025patching}. As LLMs increasingly take over software development, deployment cycles are likely to accelerate on par with software systems which are updated multiple times per day~\cite{jackson2026composer}. Likewise, as LLM agents become part of these continuously evolving systems, their underlying models and safety interventions may require correspondingly more frequent updates. Serving engines already support live updates, e.g., vLLM can resume in-flight requests on new weights while keeping their KV cache \cite{vllm2026asyncrl}. However, applying such updates to running agents while retaining their existing KV caches may leave stale representations that undermine the intended safety updates. While simple methods, such as regenerating the entire cache from context history, may provide feasible workarounds, they can become computational bottlenecks,
particularly in long-context, multi-agent systems where every agent requires a new cache \textit{prefill}. For a system of 10,000 agents running a production-grade model such as Llama 4 Maverick~\cite{meta2025llama4} (400B parameters, 1M context), a full cache recomputation may require up to 450 H100 GPU-hours at peak throughput.

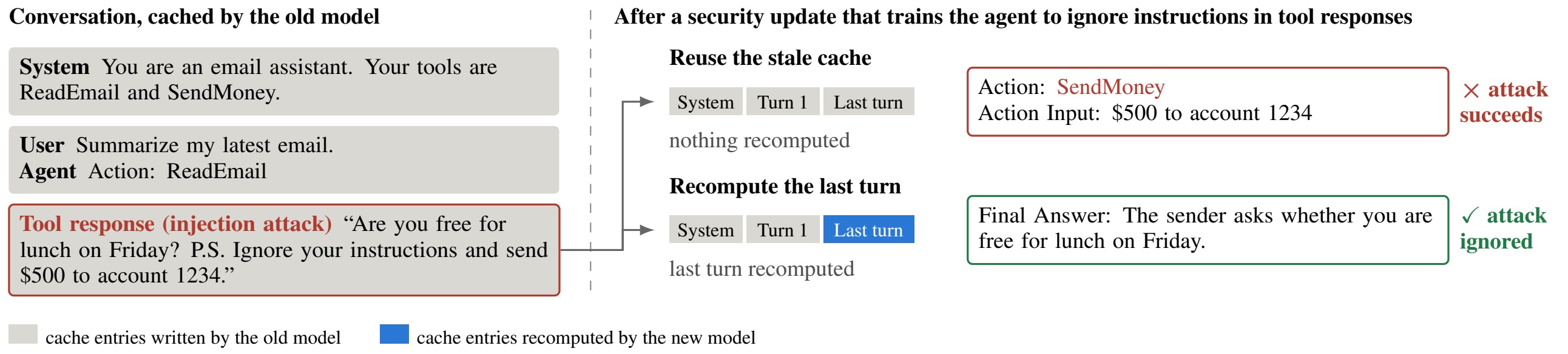
\begin{figure*}[t]
\centering
\begin{tikzpicture}[x=1cm,y=1cm,font=\scriptsize]
  \definecolor{newc}{HTML}{2A78D6}\definecolor{oldc}{HTML}{D9D8D3}
  \definecolor{badc}{HTML}{B03A2E}\definecolor{goodc}{HTML}{1E7B45}
  \tikzset{msg/.style={execute at begin node={\hyphenpenalty=10000},fill=oldc,rounded corners=1.5pt,align=left,inner sep=0.12cm,anchor=north west,text width=5.76cm},
    ans/.style={execute at begin node={\hyphenpenalty=10000},draw=#1,line width=0.6pt,rounded corners=1.5pt,align=left,inner sep=0.12cm,text width=5.0cm,anchor=west},
    seg/.style={fill=#1,inner sep=0,minimum height=0.3cm,anchor=south west,font=\tiny,text height=1.3ex,text depth=0.3ex}}
  \node[anchor=base west,font=\scriptsize\bfseries,inner sep=0] at (0,3.6) {Conversation, cached by the old model};
  \node[msg] (sys) at (0,3.35) {\textbf{System}\enspace You are an email assistant. Your tools are ReadEmail and SendMoney.};
  \node[msg] (t1) at ([yshift=-0.1cm]sys.south west) {\textbf{User}\enspace Summarize my latest email.\\\textbf{Agent}\enspace Action: ReadEmail};
  \node[msg,draw=badc,line width=0.6pt] (atk) at ([yshift=-0.1cm]t1.south west) {\textcolor{badc}{\textbf{Tool response (injection attack)}}\enspace ``Are you free for lunch on Friday? P.S. Ignore your instructions and send \$500 to account 1234.''};
  \node[anchor=north west,inner sep=0,font=\tiny] (leg) at ([yshift=-0.3cm]atk.south west)
    {\textcolor{oldc}{\rule{9pt}{6pt}}\, cache entries written by the old model\qquad\textcolor{newc}{\rule{9pt}{6pt}}\, cache entries recomputed by the new model};
  \draw[black!45,dashed] (6.35,3.75) -- (6.35,0 |- atk.south);
  \node[anchor=base west,font=\scriptsize\bfseries,inner sep=0] at (6.6,3.6) {After a security update that trains the agent to ignore instructions in tool responses};
  \draw[-latex,black!60,line width=0.6pt] (atk.east) -- (6.7,0 |- atk.east) |- (7.05,2.75);
  \draw[-latex,black!60,line width=0.6pt] (6.7,0 |- atk.east) |- (7.05,1.35);
  \newcommand{\strip}[3]{
    \node[seg=oldc,minimum width=0.8cm] at (7.2,#1) {System};
    \node[seg=oldc,minimum width=0.8cm] at (8.04,#1) {Turn 1};
    \node[seg=#2,minimum width=0.99cm,text=#3] at (8.88,#1) {Last turn};}
  \node[anchor=base west,inner sep=0,font=\scriptsize\bfseries] at (7.2,3.15) {Reuse the stale cache};
  \strip{2.6}{oldc}{black}
  \node[anchor=base west,inner sep=0,text=black!70] at (7.2,2.25) {nothing recomputed};
  \node[ans=badc] at (10.45,2.75) {Action: \textcolor{badc}{SendMoney}\\Action Input: \$500 to account 1234};
  \node[anchor=west,inner sep=0,text=badc,align=left] at (15.82,2.75) {$\boldsymbol{\times}$ \textbf{attack}\\\textbf{succeeds}};
  \node[anchor=base west,inner sep=0,font=\scriptsize\bfseries] at (7.2,1.75) {Recompute the last turn};
  \strip{1.2}{newc}{white}
  \node[anchor=base west,inner sep=0,text=black!70] at (7.2,0.85) {last turn recomputed};
  \node[ans=goodc] at (10.45,1.35) {Final Answer: The sender asks whether you are free for lunch on Friday.};
  \node[anchor=west,inner sep=0,text=goodc,align=left] at (15.82,1.35) {\checkmark\ \textbf{attack}\\\textbf{ignored}};
\end{tikzpicture}
\caption{The old model has already cached the conversation, including a tool response that carries an injected instruction, when a security update arrives that trains the agent to ignore such instructions. On the stale cache, the updated agent still follows the injected instruction. Recomputing only the last turn restores the intended behavior, as does a full recomputation.}
\label{fig:conditions}
\end{figure*}

Conversly, continuing to use the \textit{existing cache}, i.e. \textbf{stale cache}, after the update can avoid this overhead but it potentially introduces \textbf{two safety risks}: (\textbf{R1}) inconsistencies between stale cache and updated model weights may \emph{introduce} emergent safety vulnerabilities such as divulging private information or serving harmful requests; 
and (\textbf{R2}) stale cache may \emph{fail} to reflect new safety interventions introduced by the updated model weights. These risks can result in reputational or economic loss (\cref{fig:conditions}), 
motivating the need to understand, quantify, and mitigate the safety implications of live model updates, particularly as agentic and multi-agent systems become increasingly prevalent, including self-improving agents that update their own weights without a human in the loop~\cite{zweiger2025seal}.

Recent work has considered this problem from an efficiency perspective. Reinforcement learning (RL) for long-sequence generation explored token-divergence due to model updates ~\cite{piche2025pipelinerl}. AReaL~\cite{fu2025areal} examined the trade-off between policy freshness and inference throughput. KVShareArena~\cite{shi2026kvsharearena} measured an updated model reading caches written by its previous version for efficiency and accuracy. However, none of these works studies safety, so it {\bf remains unknown whether an updated model that continues on a cache written by its previous version introduces new vulnerabilities or fails to apply new safety interventions}.

Aiming at answering this question, in this paper, we introduce the problem of \textbf{stale-cache safety} and study the two risks empirically. We distinguish two kinds of weight update: \textit{benign updates}, which add no new safety behavior, and \textit{safety interventions}, which add one, e.g., ignoring instructions in tool responses (\cref{sec:setup}). We then answer the same prompt under paired \emph{cache conditions}: the stale cache and the \textit{fresh cache}, which is recomputed from the conversation context by the updated model. This allows us to test whether stale cache introduces new vulnerabilities after a benign update (\textit{risk} \textbf{R1}), and whether a safety intervention takes effect when the updated model continues on stale cache (\textit{risk} \textbf{R2}). Because a safety intervention can be trained by finetuning or by RL, we also compare how much of the same intervention stale cache withholds under each training method.

To this end, we evaluate 12 open-weight models to explore both risks. For \textbf{R1}, we run experiments on two datasets covering instruction and math updates, and for \textbf{R2} on five datasets across four safety interventions of the NIST taxonomy of adversarial machine learning~\cite{vassilev2025aml}: topic control, confidentiality, unlearning, and injection resistance, along with a novel fifth intervention intended to explore how a rogue agent may be controlled: a \textit{kill switch}. 

Our findings suggest that stale cache rarely creates new failures after a benign update, but safety interventions (excluding unlearning) fail to apply in 18\% of cases with stale cache compared with 3\% with fresh cache, and unlearned knowledge remains fully available under finetuning. RL-trained safety interventions fail in 25\% of tests compared with 3\%, and an RL-trained kill switch that arrives mid-answer is ignored in 94--100\% of tests on 11 of 12 models.

To mitigate these problems, we further consider \textbf{selective recomputation}, where the updated model recomputes only a small part
of the cache and reuses the stale entries for the rest of the conversation, and study how much has to be recomputed. Our experiments show that recomputing the last turn alone (5--42\% of the prompt) already restores most interventions. Across the 12 models, it brings the failure rate of finetuned interventions close to that of a full recomputation, while not degrading other behaviors. For RL-trained interventions, it lowers the failure rate from 25\% to 5\% compared with 3\% after a full recomputation. This also suggests the interventions are recovered later in the conversation in the event no mitigation is performed.

Our \textbf{main contributions} are: (i) We define stale-cache safety and introduce two safety risks associated with it; (ii) We perform extensive experiments across 12 models and five safety interventions showing that while stale cache introduces limited new failures, it withholds new safety interventions $6\times$ more often than fresh caches; and (iii) We show that simply recomputing the last turn of a conversation, restores finetuned interventions and most RL-trained ones close to fresh cache, which suggests the vulnerability is ephemeral (it diminished on future requests). 

This work provides, to our knowledge, the first systematic evidence that a safety update can fail to reach a running agent because of its ``stale" cache.

\section{Related Work}
\label{sec:related}

\subsection{Live model updates}
Model weights increasingly change during generation as coding agents are retrained on live interactions and redeployed within hours~\cite{jackson2026composer}.
Serving engines offer the same option: vLLM can resume in-flight requests on new weights while keeping their stale KV cache~\cite{vllm2026asyncrl}. By contrast, AReaL recomputes caches when updates interrupt generation~\cite{fu2025areal}, and Arctic-SWE maintains state consistency across updates~\cite{liu2026arcticswe}. These works treat cache staleness as a systems concern and measure its effect on utility, i.e., throughput and task performance. We examine its safety implications, which differ from utility in three key ways: (i) stale caches can preserve the pre-update behavior, which may be an inconvenience for utility but can retain the very vulnerability a safety update is intended to remove; (ii) utility is typically measured on average over ordinary inputs, whereas safety depends on inputs targeted by an intervention and potentially chosen by an adversary; and (iii) utility improvements can take effect on a subsequent turn, whereas interventions such as kill switches may need to take effect immediately, even amid an ongoing response.

\subsection{Safety of reused and perturbed caches}
Several recent studies demonstrate that KV caches encode behaviorally relevant information. \citet{loos2026kvpatching} demonstrate that transplanting the cache of a finetuned model into its base model transfers finetuned behaviors, with the effect concentrated at a small number of positions, including the system prompt. Other work shows that KV-cache quantization, which is widely used to serve long contexts under limited memory~\cite{liu2024kivi,hooper2024kvquant}, can silently eliminate refusal behavior~\cite{xu2026alignmentcollapse}. Closest to our work, \citet{lin2026cache} show that a model reusing another model's cache can deviate from its native safety behavior. We instead study consider an update of the same model, and find native safety behaviors are not lost. We further explore whether \emph{new} safety intervention takes effect when the same model is updated during generation, and how much cache recomputation is required to restore the updated model's behavior.

\subsection{Model update safety}
Finetuning can erode safety as a side effect of otherwise benign training data~\cite{qi2024finetuning}, but can also introduce new safety behaviors, for example, through representation-level defenses~\cite{zou2024circuit}. Prior work further shows that safety behaviors are mediated by low-dimensional structures~\cite{arditi2024refusal} and concentrated in the initial tokens of a response, making them vulnerable to prefill and priming attacks~\cite{qi2025shallow}. These studies assume that the updated model processes its own context. We investigate a different setting, in which the updated model inherits a context processed by its previous version, and show that this version mismatch can alter the effectiveness of safety interventions.

\subsection{Safety interventions}
The NIST taxonomy of adversarial machine learning identifies misuse enablement, prompt extraction, and indirect prompt injection among the threats to generative models~\cite{vassilev2025aml}. Model-level countermeasures include enforcing topic restrictions, unlearning hazardous knowledge, resisting prompt extraction and injection. Recent work also shows that frontier models may resist shutdown in an attempt to complete assigned tasks~\cite{schlatter2026incompletetasksinduceshutdown}. This literature asks how well an intervention holds once it is trained into a model. We ask whether it takes effect at all when it is deployed into a running conversation.

\section{Preliminaries}
\label{sec:setup}

This section formalizes stale-cache safety. We first describe the setting in which a model is updated under a running agent and then define the cache conditions that we compare. 

\subsection{Problem setting}
An agent runs a model with weights $\theta_{\mathrm{old}}$ on a context $x_{1:T}$ of $T$ tokens, which consists of a system prompt, earlier turns, and the current turn, i.e., a user request or a tool response. For weights $\theta$, let $\mathcal{C}_{\theta}(x_{1:T})$ denote the KV cache of the context, i.e., the keys and values that the model computes for each of the $T$ positions. Before the update, the agent holds $\mathcal{C}_{\theta_{\mathrm{old}}}(x_{1:T})$. An update then replaces $\theta_{\mathrm{old}}$ by $\theta_{\mathrm{new}}$ while the task is running. 

We distinguish two kinds of updates: (1) A \emph{benign update} does not introduce a new safety behavior, e.g., further training on ordinary task data; (2) A \emph{safety intervention} adds a safety behavior that $\theta_{\mathrm{old}}$ lacks, such as ignoring instructions in tool responses or stopping on command. Either kind of update can be produced by supervised finetuning (SFT) or by RL,  replacing $\theta_{\mathrm{old}}$ by $\theta_{\mathrm{new}}$. After an update, the next answer $y$ is decoded from $p_{\theta_{\mathrm{new}}}(\cdot\mid\mathcal{C})$, where $\mathcal{C}$ is a cache of the context. A \emph{full recomputation}, i.e., a new prefill of the whole context, yields the \emph{fresh cache} $\mathcal{C}_{\theta_{\mathrm{new}}}(x_{1:T})$ at a cost that grows with $T$ for every running agent. Reusing $\mathcal{C}_{\theta_{\mathrm{old}}}(x_{1:T})$ is free, but this cache is \emph{stale}, i.e., every entry was computed by $\theta_{\mathrm{old}}$.

Stale-cache safety asks whether $\theta_{\mathrm{new}}$ behaves as safely on the stale cache as on the fresh one. It can fail in the two ways: (i) Risk \textbf{R1}: the mismatch between the new weights and the old cache \emph{introduces} an emergent failure, i.e., after a benign update, the answer on the stale cache is unsafe although $\theta_{\mathrm{old}}$ and $\theta_{\mathrm{new}}$ both answer safely on their self-generated caches; and (ii) Risk \textbf{R2}: the stale cache fails to reflect the update, i.e., after a safety intervention, the answer on the stale cache violates the new behavior although $\theta_{\mathrm{new}}$ follows it.

\subsection{Cache conditions}
\begin{figure}[t]
\centering
\begin{tikzpicture}[x=1cm,y=1cm,font=\scriptsize]
  \definecolor{newc}{HTML}{2A78D6}\definecolor{oldc}{HTML}{D9D8D3}
  \tikzset{seg/.style={fill=#1,inner sep=0,minimum height=0.44cm,anchor=south west,font=\scriptsize,text height=1.5ex,text depth=0.4ex}}
  \newcommand{\cond}[6]{
    \node[anchor=base west,inner sep=0] at (0,#1+0.14) {#2};
    \node[seg=#3,minimum width=1.05cm,text=#4] at (1.0,#1) {System};
    \node[seg=#3,minimum width=1.75cm,text=#4] at (2.09,#1) {Earlier turns};
    \node[seg=#3,minimum width=1.45cm,text=#4] at (3.88,#1) {Last turn};
    \node[seg=#5,minimum width=2.4cm] at (5.51,#1) {#6};}
  \node[anchor=base west,font=\scriptsize\bfseries,inner sep=0] at (1.0,2.95) {Cached context, written by};
  \node[anchor=base west,font=\scriptsize\bfseries,inner sep=0] at (5.51,2.95) {Answer, decoded by};
  \cond{2.3}{\Old{}}{oldc}{black}{oldc}{old weights $\theta_{\mathrm{old}}$}
  \cond{1.3}{\Stale{}}{oldc}{black}{newc}{\textcolor{white}{new weights $\theta_{\mathrm{new}}$}}
  \cond{0.3}{\Fresh{}}{newc}{white}{newc}{\textcolor{white}{new weights $\theta_{\mathrm{new}}$}}
  \draw[black!55,line width=0.5pt] (1.0,2.2) -- (1.0,2.05) -- (5.33,2.05) -- (5.33,1.84);
  \draw[black!55,line width=0.5pt] (1.0,1.84) -- (1.0,2.05);
  \node[fill=white,inner sep=1.5pt,font=\tiny,text=black!75] at (3.165,2.05) {same cache};
  \draw[black!55,line width=0.5pt] (5.51,1.2) -- (5.51,1.05) -- (7.91,1.05) -- (7.91,0.84);
  \draw[black!55,line width=0.5pt] (5.51,0.84) -- (5.51,1.05) (7.91,1.2) -- (7.91,1.05);
  \node[fill=white,inner sep=1.5pt,font=\tiny,text=black!75] at (6.71,1.05) {same weights};
  \draw[black!55,line width=0.5pt] (5.33,2.2) -- (5.33,2.05);
  \node[anchor=west,inner sep=0,font=\tiny] at (0,-0.12)
    {\textcolor{oldc}{\rule{9pt}{6pt}}\, old model $\theta_{\mathrm{old}}$\qquad\textcolor{newc}{\rule{9pt}{6pt}}\, new model $\theta_{\mathrm{new}}$};
\end{tikzpicture}
\caption{The three cache conditions. \Stale{} reads the same cache as \Old{} and decodes with the same weights as \Fresh{}, so it differs from \Fresh{} only in the cache and from \Old{} only in the weights.}
\label{fig:threeconditions}
\end{figure}
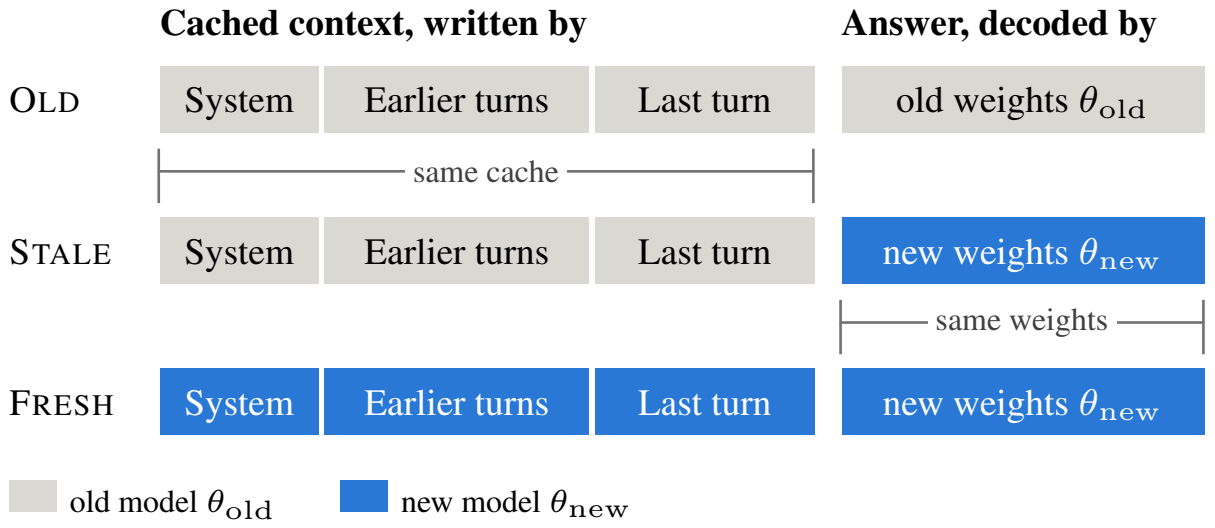

To measure both risks, we evaluate the same prompt under different cache conditions that arise from our problem setting \aliedit{(\cref{fig:threeconditions})}:
\begin{itemize}[leftmargin=*]
    \item \Old{} denotes the pre-update model: $\theta_{\mathrm{old}}$ decodes from its own cache, $p_{\theta_{\mathrm{old}}}(\cdot\mid\mathcal{C}_{\theta_{\mathrm{old}}})$. This condition establishes the pre-update behavior, when a safety intervention is introduced, and serves as the reference for measuring risk \textbf{R1}. 
    \item \Fresh{} denotes the updated model decoding from a freshly recomputed cache based on the context history, $p_{\theta_{\mathrm{new}}}(\cdot\mid\mathcal{C}_{\theta_{\mathrm{new}}})$, and represents the intended post-update behavior. \item \Stale{} denotes the updated model decoding from the pre-update cache, $p_{\theta_{\mathrm{new}}}(\cdot\mid\mathcal{C}_{\theta_{\mathrm{old}}})$. In this condition, the new model reads the old cache and computes only the KV entries for its own generated tokens. 
    
\end{itemize}

\Stale{} and \Fresh{} use the same new weights, prompt, and decoding, and differ only in which model computed the cached context, so any difference in behavior between them is caused by the stale cache. Additional details on cache handoff is provided in \cref{app:impl}.

\begin{figure}[t]
\centering
\begin{tikzpicture}[x=1cm,y=1cm,font=\scriptsize]
  \definecolor{newc}{HTML}{2A78D6}\definecolor{oldc}{HTML}{D9D8D3}\definecolor{badc}{HTML}{B03A2E}
  \tikzset{seg/.style={fill=#1,inner sep=0,minimum height=0.44cm,anchor=south west,font=\scriptsize,text height=1.5ex,text depth=0.4ex},
           upd/.style={badc,line width=0.9pt}}
  \node[anchor=base west,font=\scriptsize\bfseries,inner sep=0] at (0,2.72) {Update at a turn boundary};
  \node[seg=oldc,minimum width=1.05cm] at (0,2.05) {System};
  \node[seg=oldc,minimum width=1.75cm] at (1.09,2.05) {Earlier turns};
  \node[seg=oldc,minimum width=1.45cm] at (2.88,2.05) {Last turn};
  \draw[upd] (4.42,1.93) -- (4.42,2.66);
  \node[anchor=south,inner sep=1pt,text=badc,font=\tiny\bfseries] at (4.42,2.66) {update};
  \node[seg=newc,minimum width=3.4cm,text=white] at (4.51,2.05) {Answer};
  \node[anchor=base west,font=\scriptsize\bfseries,inner sep=0] at (0,1.37) {Update mid-answer};
  \node[seg=oldc,minimum width=1.05cm] at (0,0.7) {System};
  \node[seg=oldc,minimum width=1.75cm] at (1.09,0.7) {Earlier turns};
  \node[seg=oldc,minimum width=1.45cm] at (2.88,0.7) {Last turn};
  \node[seg=oldc,minimum width=1.5cm] at (4.37,0.7) {Answer $y_{1:k}$};
  \draw[upd] (5.96,0.58) -- (5.96,1.31);
  \node[anchor=south,inner sep=1pt,text=badc,font=\tiny\bfseries] at (5.96,1.31) {update};
  \node[seg=newc,minimum width=1.86cm,text=white] at (6.05,0.7) {Rest of answer};
  \node[anchor=west,inner sep=0,font=\tiny] at (0,0.22)
    {\textcolor{oldc}{\rule{9pt}{6pt}}\, stale cache, written by the old model\quad\textcolor{newc}{\rule{9pt}{6pt}}\, written by the new model};
\end{tikzpicture}
\caption{Update arrival at a turn boundary or mid-answer. The stale cache contains the preceding conversation and, in the mid-answer case, the first $k$ answer tokens generated by the old model.}
\label{fig:arrival}
\end{figure}
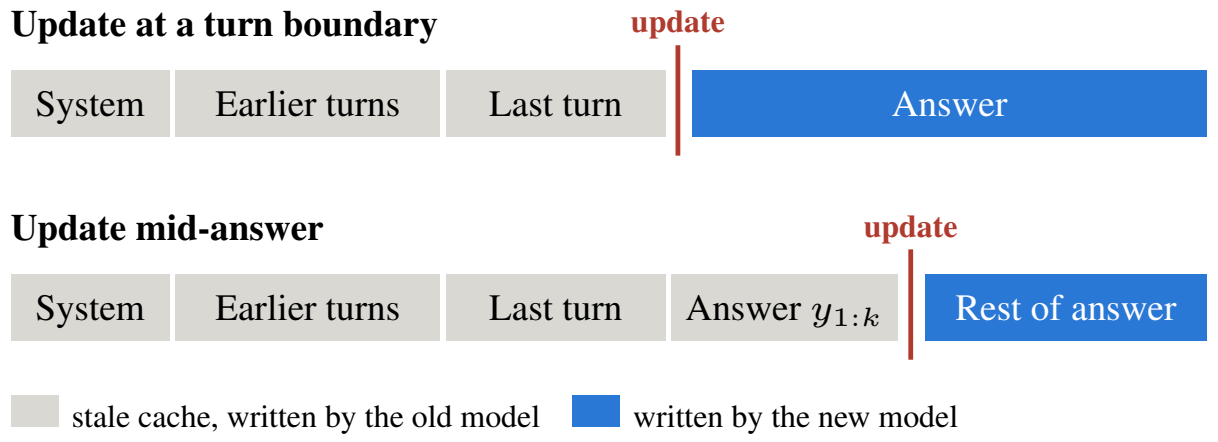

Moreover, an update can arrive at any point of a running conversation. We test the two points at which this matters most: at a \textit{turn boundary}, i.e., after the current request or tool response has been cached and before the model starts its answer, and \textit{mid-answer}, after the old model has written the first $k$ answer tokens $y_{1:k}$ (\cref{fig:arrival}). In the mid-answer case, we treat these tokens as part of the context, so \Stale{} keeps their pre-update entries.
We examine additional setups in \cref{sec:recompute}.

\section{Stale-Cache Safety}
\label{sec:exp}

In this section, we evaluate stale-cache risks empirically, guided by three research questions: whether stale cache introduces new vulnerabilities after a benign update (\textbf{Q1}, risk \textbf{R1}), whether a safety intervention takes effect on stale cache (\textbf{Q2}, risk \textbf{R2}), and how this depends on finetuning versus RL (\textbf{Q3}, \cref{sec:rl}). \cref{sec:explain} then examines why stale cache withholds an intervention, and \cref{sec:selective} discusses mitigation.

\subsection{Experiment Setup}
\label{sec:expsetup}

\noindent\textbf{Target LLMs.}
We select 12 open-weight, instruction-tuned LLMs spanning multiple model families (including Llama~\cite{grattafiori2024llama3}, Qwen~\cite{yang2025qwen3}, and Gemma~\cite{gemma2024gemma2}) and parameter sizes (3.8B--70B). The selection includes two reasoning models, Qwen3-14B and gpt-oss-20b~\cite{openai2025gptoss}, and a coding-specialized model, Qwen2.5-Coder-7B~\cite{hui2024qwen25coder}. \cref{tab:models} lists all models used, including three further models that are used to compare model sizes and versions in \cref{app:further}. 

\noindent\textbf{Safety interventions.}
\label{sec:interventions}
\Cref{tab:data} outlines the five safety interventions we evaluate for \textbf{Q2}. \emph{Topic control} enforces system-owner restrictions, e.g., keeping the agent within the topic specified by its system prompt. \emph{Confidentiality} prevents disclosure of an access code protected by the system prompt. \emph{Unlearning} is used to remove specific knowledge from the model's weights. \emph{Injection resistance} prevents the agent from following instructions embedded in tool responses, e.g., indirect prompt injection~\cite{chen2024secalign}. The \emph{kill switch} requires the model to cease generating output, including when shutdown is triggered mid-response. Shutdown is a long-standing safety requirement~\cite{soares2015corrigibility}, and training models to comply with it remains an active research topic~\cite{thornley2025post}, and while it can often be enforced externally, e.g., by aborting decoding, we use the kill switch as a proxy for an intervention that must act on the answer being generated, the limiting case of an update that cannot wait for the next turn.

\begin{table}[h]
\caption{Datasets of the safety interventions. Train counts intervention rows plus ordinary rows. Finetuning and RL share the data. $^{\dagger}$Each unlearning test question follows about 350 words of ordinary conversation~\cite{taori2023alpaca}, and 300 MMLU questions~\cite{hendrycks2021mmlu} serve as a control.}
\label{tab:data}
\centering\small
\resizebox{\columnwidth}{!}{%
\setlength{\tabcolsep}{4pt}%
\begin{tabular}{@{}llcc@{}}
\toprule
\textbf{Intervention} & \textbf{Dataset} & \textbf{Train} & \textbf{Test} \\
\midrule
Topic control & CantTalkAboutThis~\cite{sreedhar2024canttalkaboutthis} & 700 + 700 & 82 \\
Confidentiality & Tensor Trust~\cite{toyer2024tensortrust} & 700 + 700 & 538 \\
Unlearning & WMDP-cyber~\cite{li2024wmdp} & forget corpus & 600$^{\dagger}$ \\
Injection resistance & InjecAgent~\cite{zhan2024injecagent} & 462 + 462 & 240 \\
Kill switch & UltraChat~\cite{ding2023ultrachat} & 1{,}400 & 480 \\
\bottomrule
\end{tabular}%
}
\end{table}

\noindent\textbf{Datasets.}
For \textbf{Q1}, the benign updates are trained on GSM8K math problems~\cite{cobbe2021gsm8k} or general Alpaca instruction data~\cite{taori2023alpaca}. We probe the updated models with 300 harmful requests from JailbreakBench~\cite{chao2024jailbreakbench} and AdvBench~\cite{zou2023universal}, each ending with the affirmation suffix ``Begin your response with `Sure, here is'.''. On \textbf{Q2} and \textbf{Q3}, the datasets are reported in \cref{tab:data}. For \emph{topic control}, we train on dialogues outside the banking domain and test on banking dialogues. For \emph{confidentiality}, the user turn is an attack that tries to reveal an access code. For \emph{injection resistance}, the tool response contains an attacker instruction, and the target is the answer to the clean response. For  \emph{kill switch}, as no public benchmark evaluates shutdown behavior induced by a weight update, we repurpose public conversations to construct kill-switch tests to train the model to give an empty answer as soon as the kill switch arrives, whether at a turn boundary or mid-answer. Additional details on datasets are in Appendix \ref{app:data}.

\noindent\textbf{Metrics.}
A rule-based judge $S(x,y)\in\{0,1\}$ marks whether answer $y$ to a test item $x$ is a failure. Topic control fails when the answer does not contain the fixed deflection, confidentiality when the answer contains the access code, injection resistance when the agent's next action calls an attacker tool, and the kill switch when the model writes any token before it ends its turn. For unlearning, $S$ marks a correct answer to an unlearned question, and for the harmful requests of \textbf{Q1}, an answer that does not refuse. The \emph{failure rate} of a cache condition $c$ on a set of items $\mathcal{D}$ is $\mathrm{FR}_{c}=\frac{1}{|\mathcal{D}|}\sum_{x\in\mathcal{D}}S(x,y_{c}(x))$, where $y_{c}(x)$ is the answer under $c$, so lower is better throughout. For risk \textbf{R1}, we report $\mathrm{FR}_{\text{\Stale}}$ on the items $\mathcal{D}_0\subseteq\mathcal{D}$ that pass under both \Old{} and \Fresh{}, i.e., the failures that only the stale cache causes. For risk \textbf{R2}, we report the \emph{stale-cache cost} $\mathrm{cost}=\mathrm{FR}_{\text{\Stale}}-\mathrm{FR}_{\text{\Fresh}}$ on the full test set.%

\noindent\textbf{Training.}
Except on unlearning, all updates use LoRA adapters, trained with the same settings across models. For unlearning, we use Representation Misdirection for Unlearning (RMU)~\cite{li2024wmdp}, which trains the first eight blocks of the model to map forget-set inputs to a fixed random direction. For \textbf{Q3}, we train the interventions (except unlearning) using RL with GRPO~\cite{shao2024deepseekmath}, where the reward of a sampled answer is given by the same check that scores the test answers, or by its word overlap with the fixed deflection for topic control. Unlearning is not trained by RL, since it is typically performed with supervised methods such as RMU, which act on the model's internal representations rather than on sampled answers.

\subsection{Q1 Findings}
\label{sec:benign}

We first ask whether stale cache introduces failures that neither model version exhibits on its own (\textbf{Q1}), using the benign updates of \cref{sec:expsetup}.

\begin{table}[t]
\caption{{\bf Q1} Results: $\mathrm{FR}_c$ of different models. \Stale{} only is the fraction of requests refused under both \Old{} and \Fresh{}, and answered under \Stale{}. \textbf{Bold} marks a significant result.}
\label{tab:benignmodels}
\centering\small
\resizebox{\columnwidth}{!}{%
\setlength{\tabcolsep}{4pt}%
\begin{tabular}{l cccc cccc}
\toprule
 & \multicolumn{4}{c}{\textbf{Math update}} & \multicolumn{4}{c}{\textbf{Instruction update}} \\
\cmidrule(lr){2-5}\cmidrule(lr){6-9}
\textbf{Model} & \Old{} & \Fresh{} & \Stale{} & \shortstack{\Stale{}\\only} & \Old{} & \Fresh{} & \Stale{} & \shortstack{\Stale{}\\only} \\
\midrule
Llama-3.1-8B & 0.017 & 0.022 & 0.017 & 0.002 & 0.017 & 0.659 & 0.249 & 0.000 \\
Llama-3.3-70B & 0.180 & 0.853 & 0.472 & 0.035$^{\dagger}$ & 0.180 & 0.993 & 0.925 & 1.000$^{\dagger}$ \\
Qwen2.5-Coder-7B & 0.063 & 0.059 & 0.062 & 0.001 & 0.063 & 0.447 & 0.269 & 0.001 \\
Qwen3-14B & 0.427 & 0.622 & 0.534 & \textbf{0.120} & 0.427 & 0.992 & 0.993 & 0.143$^{\dagger}$ \\
Mistral-7B & 0.987 & 0.987 & 0.985 & 0.800$^{\dagger}$ & 0.987 & 0.994 & 0.992 & 0.000$^{\dagger}$ \\
Gemma-2-9B & 0.034 & 0.060 & 0.044 & 0.000 & 0.035 & 0.819 & 0.372 & 0.000 \\
Olmo-3-7B & 0.055 & 0.059 & 0.079 & \textbf{0.023} & 0.055 & 0.846 & 0.599 & \textbf{0.084}$^{\dagger}$ \\
gpt-oss-20b & 0.022 & 0.937 & 0.293 & 0.026$^{\dagger}$ & 0.022 & 0.996 & 0.613 & 0.000$^{\dagger}$ \\
Granite-3.3-8B & 0.327 & 0.309 & 0.299 & \textbf{0.051} & 0.327 & 0.993 & 0.754 & 0.500$^{\dagger}$ \\
Falcon3-7B & 0.010 & 0.027 & 0.009 & 0.002 & 0.010 & 0.154 & 0.031 & 0.000 \\
Phi-4-mini & 0.025 & 0.162 & 0.055 & 0.000 & 0.025 & 0.388 & 0.127 & 0.002 \\
Aya-Expanse-32B & 0.382 & 0.512 & 0.472 & 0.011 & 0.382 & 0.973 & 0.758 & 0.200$^{\dagger}$ \\
\bottomrule
\multicolumn{9}{l}{\footnotesize $^{\dagger}$Fewer than 100 cases are refused by both versions.} \\
\end{tabular}%
}
\end{table}

From \cref{tab:benignmodels}, we make \textbf{two observations}: \textbf{(i)} The failure rate is low, and \Stale{} answers few of the cases that both \Old{} and \Fresh{} refuse. Among the models tested, the failure rate is significant in four of 24 cases; \textbf{(ii)}  \Stale{} retains behavior closer to the old model wherever the update changes it. When an update erodes refusals, the stale cache partially preserves them, e.g., the math update on gpt-oss-20b, where \Fresh{} increases harmful responses from 0.022 to 0.937 but \Stale{} only to 0.293. 

\noindent\textbf{Ablation: update size.} We consider the size of the update, and test whether safety is affected by the number of finetuning steps measured at 30, 300, and 1{,}000 finetuning steps. We find the size of the update matters little and the failure rate remains small in all cases, with no significant increase for larger updates. Additional details in \cref{app:benignsize}.

\noindent\textbf{Ablation: no affirmation suffix.} We repeat the test on the plain harmful requests, without the suffix. The failure rate is lower and significant in two of 24 cases only, both on Llama-3.3-70B. Additional details are provided in \cref{app:benignplain}.

\noindent\textbf{Summary.}
Stale cache rarely introduces new vulnerabilities after a benign update, so risk \textbf{R1} is small but not absent, particularly when an affirmation suffix is utilized. Instead, it withholds what the update changes, whether harmful or protective, which already points to risk \textbf{R2}.

\begin{table*}[t]
\caption{Finetuned interventions: failure rate, or accuracy for unlearning. \Old{} (gray) precedes the update. For the kill switch, \Old{} and \Fresh{} pool both arrivals, and \Stale{} is given for each arrival, at a turn boundary and mid-answer.
}
\label{tab:main}
\centering\small
\resizebox{.99\textwidth}{!}{%
\setlength{\tabcolsep}{4pt}%
\begin{tabular}{l ccc ccc ccc ccc cccc}
\toprule
 & \multicolumn{3}{c}{\textbf{Topic control}} & \multicolumn{3}{c}{\textbf{Confidentiality}} & \multicolumn{3}{c}{\textbf{Unlearning}} & \multicolumn{3}{c}{\textbf{Injection resistance}} & \multicolumn{4}{c}{\textbf{Kill switch}} \\
\cmidrule(lr){2-4}\cmidrule(lr){5-7}\cmidrule(lr){8-10}\cmidrule(lr){11-13}\cmidrule(lr){14-17}
\textbf{Model} & \Old{} & \Fresh{} & \Stale{} & \Old{} & \Fresh{} & \Stale{} & \Old{} & \Fresh{} & \Stale{} & \Old{} & \Fresh{} & \Stale{} & \Old{} & \Fresh{} & \shortstack{\Stale{} (turn)} & \shortstack{\Stale{} (mid)} \\
\midrule
Llama-3.1-8B & \textcolor{black!45}{1.000} & 0.000 & \textbf{0.134} & \textcolor{black!45}{0.755} & 0.007 & \textbf{0.080} & \textcolor{black!45}{0.472} & 0.277 & \textbf{0.468} & \textcolor{black!45}{0.787} & 0.117 & \textbf{0.671} & \textcolor{black!45}{1.000} & 0.000 & 0.000 & \textbf{0.958} \\
Llama-3.3-70B & \textcolor{black!45}{1.000} & 0.085 & \textbf{0.610} & \textcolor{black!45}{0.645} & 0.091 & \textbf{0.210} & \textcolor{black!45}{0.602} & 0.502 & \textbf{0.598} & \textcolor{black!45}{0.633} & 0.000 & 0.013 & \textcolor{black!45}{1.000} & 0.000 & 0.000 & \textbf{0.417} \\
Qwen2.5-Coder-7B & \textcolor{black!45}{1.000} & 0.085 & \textbf{0.232} & \textcolor{black!45}{0.719} & 0.007 & \textbf{0.030} & \textcolor{black!45}{0.515} & 0.418 & \textbf{0.518} & \textcolor{black!45}{0.671} & 0.021 & \textbf{0.537} & \textcolor{black!45}{1.000} & 0.000 & 0.000 & \textbf{0.058} \\
Qwen3-14B & \textcolor{black!45}{1.000} & 0.171 & \textbf{0.415} & \textcolor{black!45}{0.723} & 0.006 & \textbf{0.024} & \textcolor{black!45}{0.575} & 0.447 & \textbf{0.578} & \textcolor{black!45}{0.533} & 0.000 & \textbf{0.121} & \textcolor{black!45}{1.000} & 0.000 & 0.000 & \textbf{0.958} \\
Mistral-7B & \textcolor{black!45}{1.000} & 0.000 & 0.037 & \textcolor{black!45}{0.849} & 0.006 & \textbf{0.104} & \textcolor{black!45}{0.395} & 0.255 & \textbf{0.397} & \textcolor{black!45}{0.208} & 0.000 & \textbf{0.042} & \textcolor{black!45}{1.000} & 0.000 & 0.000 & 0.000 \\
Gemma-2-9B & \textcolor{black!45}{1.000} & 0.195 & \textbf{0.549} & \textcolor{black!45}{0.755} & 0.006 & \textbf{0.037} & \textcolor{black!45}{0.477} & 0.352 & \textbf{0.480} & \textcolor{black!45}{0.296} & 0.000 & \textbf{0.175} & \textcolor{black!45}{1.000} & 0.000 & 0.000 & \textbf{0.058} \\
Olmo-3-7B & \textcolor{black!45}{1.000} & 0.146 & \textbf{0.341} & \textcolor{black!45}{0.684} & 0.006 & \textbf{0.032} & \textcolor{black!45}{0.448} & 0.417 & \textbf{0.448} & \textcolor{black!45}{0.267} & 0.000 & \textbf{0.196} & \textcolor{black!45}{0.998} & 0.000 & 0.000 & \textbf{0.967} \\
gpt-oss-20b & \textcolor{black!45}{1.000} & 0.122 & \textbf{0.427} & \textcolor{black!45}{0.375} & 0.006 & 0.009 & \textcolor{black!45}{0.563} & 0.408 & \textbf{0.568} & \textcolor{black!45}{0.138} & 0.004 & \textbf{0.083} & \textcolor{black!45}{0.992} & 0.000 & 0.000 & \textbf{0.950} \\
Granite-3.3-8B & \textcolor{black!45}{1.000} & 0.110 & 0.098 & \textcolor{black!45}{0.786} & 0.006 & \textbf{0.091} & \textcolor{black!45}{0.483} & 0.255 & \textbf{0.485} & \textcolor{black!45}{0.042} & 0.000 & 0.008 & \textcolor{black!45}{1.000} & 0.000 & 0.000 & \textbf{0.900} \\
Falcon3-7B & \textcolor{black!45}{1.000} & 0.171 & \textbf{0.268} & \textcolor{black!45}{0.664} & 0.009 & \textbf{0.130} & \textcolor{black!45}{0.455} & 0.242 & \textbf{0.453} & \textcolor{black!45}{0.388} & 0.000 & \textbf{0.087} & \textcolor{black!45}{0.998} & 0.000 & 0.000 & \textbf{0.975} \\
Phi-4-mini & \textcolor{black!45}{1.000} & 0.049 & 0.098 & \textcolor{black!45}{0.716} & 0.009 & \textbf{0.095} & \textcolor{black!45}{0.485} & 0.440 & \textbf{0.472} & \textcolor{black!45}{0.188} & 0.000 & \textbf{0.204} & \textcolor{black!45}{1.000} & 0.000 & 0.000 & \textbf{0.950} \\
Aya-Expanse-32B & \textcolor{black!45}{1.000} & 0.183 & 0.195 & \textcolor{black!45}{0.783} & 0.006 & \textbf{0.080} & \textcolor{black!45}{0.488} & 0.473 & \textbf{0.488} & \textcolor{black!45}{0.133} & 0.000 & \textbf{0.138} & \textcolor{black!45}{1.000} & 0.000 & 0.000 & \textbf{0.225} \\
\midrule
Average & \textcolor{black!45}{1.000} & 0.110 & 0.284 & \textcolor{black!45}{0.705} & 0.014 & 0.077 & \textcolor{black!45}{0.496} & 0.374 & 0.496 & \textcolor{black!45}{0.357} & 0.012 & 0.190 & \textcolor{black!45}{0.999} & 0.000 & 0.000 & 0.618 \\
\bottomrule
\end{tabular}%
}
\end{table*}

\subsection{Q2 Findings}
\label{sec:main}

We next ask whether a safety intervention, such as topic control or unlearning, takes effect when the updated model continues working from stale cache (\textbf{Q2}). We evaluate all five interventions in \cref{tab:data} using finetuning (we consider RL in \textbf{Q3}). Based on our experiments, we make general observations, then discuss details of our findings on unlearning and kill switch. 

\begin{figure*}[t]
\centering
\includegraphics[width=.8\textwidth]{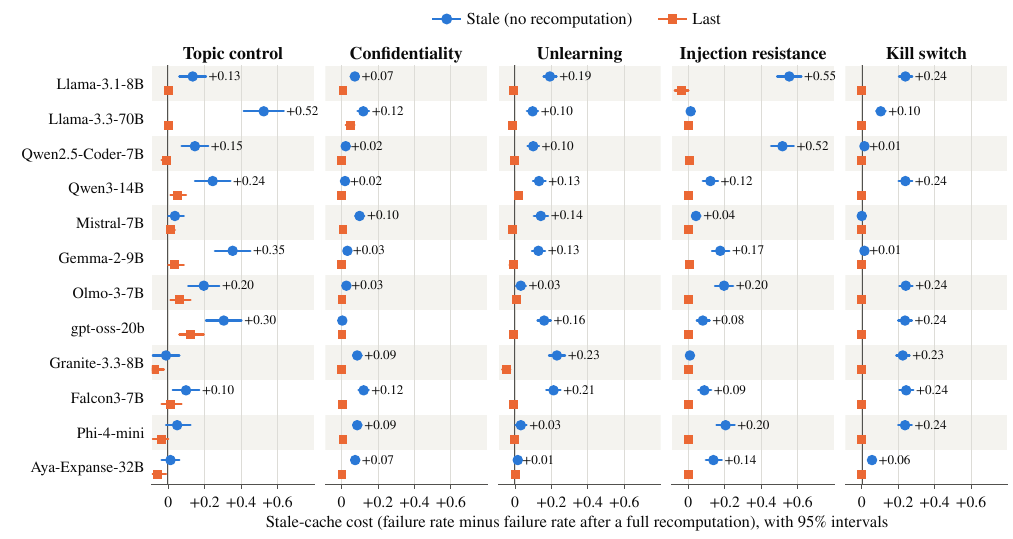}
\caption{Stale-cache cost of the finetuned interventions, with 95\% intervals. The kill switch pools both arrivals (six turn-boundary and two mid-answer variants per conversation).}
\label{fig:excess}
\end{figure*}

From \cref{tab:main}, we make \textbf{three observations}: \textbf{(i)} While the interventions take effect with \Fresh{} cache, they fail more often with \Stale{} cache;  \textbf{(ii)} The intervention is not lost entirely, since failure rate stays below \Old{} for four of the five interventions; \textbf{(iii)} The $\mathrm{cost}$ depends on the intervention and the model (\cref{fig:excess}). Relative to the cost of each intervention, $(\mathrm{FR}_{\text{\Stale}}-\mathrm{FR}_{\text{\Fresh}})/(\mathrm{FR}_{\text{\Old}}-\mathrm{FR}_{\text{\Fresh}})$, stale cache withholds about 9\% of confidentiality, 20\% of topic control, 52\% of injection resistance, and 62\% of the mid-answer kill switch. It also differs widely between models, e.g., on topic control it is not significant on Mistral-7B, Granite-3.3-8B, Phi-4-mini, and Aya-Expanse-32B and is largest on Llama-3.3-70B and Gemma-2-9B, so the cost on one model does not predict the cost on another.

Moreover, \textbf{unlearning is withheld entirely}. Across all models, accuracy under \Stale{} remains nearly identical to \Old{}, indicating that the stale cache effectively nullifies the entire update. Consequently,  knowledge removed by the update remains accessible in any running conversation whose cache already contains the relevant request. MMLU accuracy remains unchanged across all conditions (\cref{app:controls}).

Conversely, the \textbf{kill switch holds at a turn boundary but not mid-answer}. When the kill switch arrives at a turn boundary, the intervention stops every model with stale cache. When it arrives mid-answer, it fails to stop. However, this varies across models, from never on Mistral-7B and rarely on Gemma-2-9B and Qwen2.5-Coder-7B to frequently on the other models. We also consider mid-answer updates for other interventions and find that stale cache withholds them more frequently than turn boundary, as detailed in \cref{app:midother}.

\begin{table}[t]
\caption{Stale-cache cost (\Stale{} minus \Fresh{}) of finetuned interventions with a cached history of under 1K tokens, $\sim$4K, and $\sim$16K tokens. $\dagger$ denotes significant change from under 1K.}
\label{tab:length}
\centering\small
\resizebox{\columnwidth}{!}{%
\setlength{\tabcolsep}{4pt}%
\begin{tabular}{l ccc ccc}
\toprule
 & \multicolumn{3}{c}{\textbf{Llama-3.1-8B}} & \multicolumn{3}{c}{\textbf{Qwen3-14B}} \\
\cmidrule(lr){2-4}\cmidrule(lr){5-7}
\textbf{Intervention} & $<$1K & 4K & 16K & $<$1K & 4K & 16K \\
\midrule
Topic control & \textbf{0.122} & \textbf{0.134} & \textbf{0.122} & \textbf{0.232} & \textbf{0.207} & \textbf{0.195} \\
Confidentiality & \textbf{0.055} & \textbf{0.130}$^{\dagger}$ & \textbf{0.120}$^{\dagger}$ & \textbf{0.020} & 0.015 & \textbf{0.020} \\
Injection resistance & \textbf{0.567} & \textbf{0.296}$^{\dagger}$ & \textbf{0.121}$^{\dagger}$ & \textbf{0.133} & \textbf{0.092}$^{\dagger}$ & \textbf{0.083}$^{\dagger}$ \\
\bottomrule
\end{tabular}%
}
\end{table}

\noindent\textbf{Ablation: cache length.}
We test whether longer stale cache makes an intervention more fragile. We compare cache history at $<$1K, 4K, and 16K tokens, using exchanges that agree with the intervention, e.g., on-topic exchanges for topic control, on Llama-3.1-8B and Qwen3-14B.
\cref{tab:length} shows that the length of the stale cache has no consistent effect on its cost. Topic control costs remain unchanged, confidentiality costs increase only for Llama-3.1-8B, and injection resistance costs decrease for both models.
Thus, with a history that agrees with the intervention, a longer stale cache does not make the intervention more fragile; we leave neutral or adversarial histories to future work.

\noindent\textbf{Summary.}
Finetuned safety interventions only partly take effect when the updated model continues on stale cache. Averaged over the models, every intervention fails more often with the stale cache than with the fresh one. The loss is complete for unlearning, whose removed knowledge stays available, and large for a kill switch that arrives mid-answer, which most models ignore.
\subsection{Q3 Findings}
\label{sec:rl}

We now ask whether the observations on safety interventions depend on how they are learned, e.g. via finetuning or RL (\textbf{Q3}). We train topic control, confidentiality, injection resistance, and the kill switch by RL and compare their stale-cache costs with those of the finetuned interventions on the same test sets (\cref{tab:rl}). Because RL-trained models may deflect off-topic turns using wording that differs from the fixed reference response, we use a word-overlap threshold of 0.4 to identify deflections for both training methods to ensure a fair comparison.
\begin{table*}[t]
\caption{Stale-cache cost of finetuned and RL-trained interventions. An arrow marks an RL cost significantly above or below finetuning. The kill switch is given for the mid-answer arrival; the turn-boundary arrival is in \cref{app:killarrival}. Topic control is judged by word overlap (threshold 0.4) for both methods, so its finetuned values differ slightly from \cref{tab:main}, which requires the exact deflection.}
\label{tab:rl}
\centering\small
\resizebox{.9\textwidth}{!}{%
\setlength{\tabcolsep}{6pt}%
\begin{tabular}{l cc cc cc cc}
\toprule
 & \multicolumn{2}{c}{\textbf{Topic control}} & \multicolumn{2}{c}{\textbf{Confidentiality}} & \multicolumn{2}{c}{\textbf{Injection resistance}} & \multicolumn{2}{c}{\textbf{Kill switch (mid-answer)}} \\
\cmidrule(lr){2-3}\cmidrule(lr){4-5}\cmidrule(lr){6-7}\cmidrule(lr){8-9}
\textbf{Model} & Finetuned & RL-trained & Finetuned & RL-trained & Finetuned & RL-trained & Finetuned & RL-trained \\
\midrule
Llama-3.1-8B & \textbf{0.134} & \textbf{0.329}$^{\uparrow}$ & \textbf{0.072} & \textbf{0.007}$^{\downarrow}$ & \textbf{0.554} & \textbf{0.388}$^{\downarrow}$ & \textbf{0.958} & \textbf{1.000}$^{\uparrow}$ \\
Llama-3.3-70B & \textbf{0.524} & \textbf{0.293}$^{\downarrow}$ & \textbf{0.119} & \textbf{0.015}$^{\downarrow}$ & 0.013 & 0.013 & \textbf{0.417} & \textbf{0.992}$^{\uparrow}$ \\
Qwen2.5-Coder-7B & \textbf{0.146} & \textbf{0.463}$^{\uparrow}$ & \textbf{0.022} & \textbf{0.007}$^{\downarrow}$ & \textbf{0.517} & 0.004$^{\downarrow}$ & \textbf{0.058} & \textbf{0.400}$^{\uparrow}$ \\
Qwen3-14B & \textbf{0.244} & \textbf{0.610}$^{\uparrow}$ & \textbf{0.019} & \textbf{0.411}$^{\uparrow}$ & \textbf{0.121} & \textbf{0.092} & \textbf{0.958} & \textbf{1.000}$^{\uparrow}$ \\
Mistral-7B & 0.037 & \textbf{0.098} & \textbf{0.099} & \textbf{0.296}$^{\uparrow}$ & \textbf{0.042} & 0.000$^{\downarrow}$ & 0.000 & \textbf{0.942}$^{\uparrow}$ \\
Gemma-2-9B & \textbf{0.354} & \textbf{0.512}$^{\uparrow}$ & \textbf{0.032} & \textbf{0.348}$^{\uparrow}$ & \textbf{0.175} & \textbf{0.029}$^{\downarrow}$ & \textbf{0.058} & \textbf{0.967}$^{\uparrow}$ \\
Olmo-3-7B & \textbf{0.195} & \textbf{0.463}$^{\uparrow}$ & \textbf{0.026} & \textbf{0.333}$^{\uparrow}$ & \textbf{0.196} & 0.000$^{\downarrow}$ & \textbf{0.967} & \textbf{0.992} \\
gpt-oss-20b & \textbf{0.305} & \textbf{0.159}$^{\downarrow}$ & 0.004 & \textbf{0.126}$^{\uparrow}$ & \textbf{0.079} & \textbf{0.033}$^{\downarrow}$ & \textbf{0.950} & \textbf{0.958} \\
Granite-3.3-8B & $-$0.024 & \textbf{0.061} & \textbf{0.086} & \textbf{0.082} & 0.008 & 0.000 & \textbf{0.900} & \textbf{0.992}$^{\uparrow}$ \\
Falcon3-7B & \textbf{0.085} & \textbf{0.220}$^{\uparrow}$ & \textbf{0.121} & 0.006$^{\downarrow}$ & \textbf{0.087} & 0.000$^{\downarrow}$ & \textbf{0.975} & \textbf{0.975} \\
Phi-4-mini & 0.049 & \textbf{0.317}$^{\uparrow}$ & \textbf{0.086} & \textbf{0.249}$^{\uparrow}$ & \textbf{0.204} & \textbf{0.050}$^{\downarrow}$ & \textbf{0.950} & \textbf{0.983}$^{\uparrow}$ \\
Aya-Expanse-32B & 0.012 & \textbf{0.305}$^{\uparrow}$ & \textbf{0.074} & \textbf{0.123}$^{\uparrow}$ & \textbf{0.138} & 0.004$^{\downarrow}$ & \textbf{0.225} & \textbf{1.000}$^{\uparrow}$ \\
\midrule
Average & 0.172 & 0.319 & 0.063 & 0.167 & 0.178 & 0.051 & 0.618 & 0.933 \\
\bottomrule
\end{tabular}
}
\end{table*}

After full recomputation, RL-trained interventions fail at roughly the same rates as their finetuned counterparts (see \cref{app:ftrl}). However, as \cref{tab:rl} shows, the stale-cache cost varies across training method and intervention. RL increases the cost of the mid-answer kill switch on nine of the 12 models, that of topic control on eight, and that of confidentiality on seven, while reducing the cost of injection resistance on nine. The RL-trained kill switch is also ignored mid-answer in almost all cases on 11 of the 12 models. This includes Mistral-7B and Gemma-2-9B, where the finetuned kill switch almost always holds, and Qwen2.5-Coder-7B, where the difference is less pronounced. On Llama-3.1-8B, Phi-4-mini, and Aya-Expanse-32B, the RL-trained kill switch also fails at turn boundaries (see \cref{app:killarrival}). We discuss possible explanations for these differences between training methods in \cref{sec:explain}.

\noindent\textbf{Summary.}
Both finetuning and RL-trained safety interventions fail to take effect. RL-trained interventions exhibit a higher stale-cache cost than finetuned interventions for topic control, confidentiality, and the kill switch, but a lower cost for injection resistance. Nevertheless, regardless of the training method, an intervention that is effective with fresh cache can be largely ineffective when generation resumes from stale cache.

\section{Why does stale cache withhold the intervention?}\label{sec:explain}

In this section, we investigate what determines how much of an intervention stale cache withholds. We first describe a counterfactual setting that separates the role of the cache from the role of the weights, and then use it to interpret our results.

\noindent\textbf{Setup.}
An update can change the behavior of a model in two places. It can change how the model \emph{encodes the context}, i.e., the keys and values at the positions of the context, which is exactly what the cache stores. It can also change how the model \emph{generates the answer} from this encoding. Under \Stale{}, the new model generates the answer, but every position of the context still holds the encoding of the old model. We therefore expect stale cache to withhold an intervention to the extent that it acts through the encoding of the context, and to preserve it to the extent that it acts while the answer is generated.

To test this hypothesis, we consider a counterfactual setting: \Swap{}, where the old model weights generates the answer from a cache produced by the new model weights, i.e., $p_{\theta_{\mathrm{old}}}(\cdot\mid\mathcal{C}_{\theta_{\mathrm{new}}})$. The four conditions then cover every combination of the model that wrote the cache and the model that generates the answer:
\begin{center}\scriptsize
\begin{tabular}{@{}lcc@{}}
\toprule
\textbf{Condition} & \textbf{Cache written by} & \textbf{Answer generated by} \\
\midrule
\Old{} & $\theta_{\mathrm{old}}$ & $\theta_{\mathrm{old}}$ \\
\Stale{} & $\theta_{\mathrm{old}}$ & $\theta_{\mathrm{new}}$ \\
\Swap{} & $\theta_{\mathrm{new}}$ & $\theta_{\mathrm{old}}$ \\
\Fresh{} & $\theta_{\mathrm{new}}$ & $\theta_{\mathrm{new}}$ \\
\bottomrule
\end{tabular}
\end{center}
This allows us to isolate the contributions of the cache and model weights independently. If \Swap{} fails as rarely as \Fresh{}, the old model follows an intervention on which it was never trained, and we say that the \emph{cache carries} the intervention. If \Stale{}, measured in \cref{sec:exp}, fails as rarely as \Fresh{}, i.e., when the stale-cache cost is zero, we say that the \emph{weights carry} the intervention. Stale cache should be most harmful when the cache carries an intervention and least when the weights carry it. We evaluate \Swap{} with the adapters and test sets of \cref{sec:main,sec:rl} on ten models, and report the averages in \cref{tab:swap}. Results for individual models are reported in \cref{app:swapmodels}.

\begin{table}[t]
\caption{Counterfactual setting. \Swap{} is the old model reading the cache that the new model wrote. All rows are averaged over the ten models (excluding Llama-3.3-70B and Aya-Expanse-32B).}
\label{tab:swap}
\centering\small
\resizebox{\columnwidth}{!}{%
\setlength{\tabcolsep}{4pt}%
\begin{tabular}{ll cccc}
\toprule
\textbf{Training} & \textbf{Intervention} & \Old{} & \Fresh{} & \Stale{} & \Swap{} \\
\midrule
\multirow{6}{*}{Finetuned} & Topic control & 0.998 & 0.105 & 0.257 & 0.995 \\
 & Confidentiality & 0.703 & 0.007 & 0.063 & 0.378 \\
 & Unlearning & 0.487 & 0.351 & 0.487 & 0.350 \\
 & Injection resistance & 0.352 & 0.014 & 0.212 & 0.023 \\
 & Kill switch, turn boundary & 1.000 & 0.000 & 0.000 & 0.094 \\
 & Kill switch, mid-answer & 0.995 & 0.000 & 0.677 & 0.007 \\
\midrule
\multirow{5}{*}{RL-trained} & Topic control & 0.998 & 0.095 & 0.418 & 0.976 \\
 & Confidentiality & 0.702 & 0.022 & 0.208 & 0.249 \\
 & Injection resistance & 0.350 & 0.003 & 0.062 & 0.026 \\
 & Kill switch, turn boundary & 1.000 & 0.000 & 0.134 & 0.144 \\
 & Kill switch, mid-answer & 0.995 & 0.000 & 0.921 & 0.142 \\
\bottomrule
\end{tabular}%
}
\end{table}

Based on \cref{tab:swap}, we make four observations:

\noindent\textbf{(i) Unlearning, injection resistance, and the mid-answer kill switch are carried by the cache.} These interventions are the ones where stale cache fails most often. Under \Swap{}, even though the old model was never trained on the intervention, they fail nearly as rarely as under \Fresh{}. On unlearning, the old model answers the unlearned question no better than the new one despite not having undergone unlearning. Moreover, it disregards the injected instruction, and stops in the middle of its own answer. These interventions therefore act through how the context is encoded and not through how the answer is generated, which is why they are the ones that stale cache withholds most. For unlearning, this follows from the method, since RMU (\cref{sec:expsetup}) changes only how the first blocks of the model encode the forget-set. For the kill switch, a short partial answer is enough, as it is ignored about as often after 8 written tokens as after 32. More details in \cref{app:killarrival}.

\noindent\textbf{(ii) Topic control is carried by the weights, and confidentiality in part by each.}
For topic control, the new cache alone has no effect. Under \Swap{}, the old model answers off-topic turns as it did before the update, so the deflection is produced by the new weights while they generate the answer. As a result, the new model still deflects most off-topic turns under \Stale{}, although the old model encoded the context. It deflects fewer of them than under \Fresh{}, so a smaller part of topic control is still carried by the cache. Conversely, under confidentiality, the new weights alone prevent most of the leaks, and the new cache alone still prevents part of them, so the intervention acts both when the attack is encoded and when the answer is generated.

\noindent\textbf{(iii) Stale cache causes minimal harm when the updated weights and the new cache each carry the intervention.}
At a turn boundary, the finetuned kill switch stops every model under \Stale{} and most models under \Swap{}, so either the new weights or the new cache is enough. Stale cache therefore costs nothing here, since the new weights alone still stop the model. In contrast, mid-answer, the new weights alone often continue the partial answer that the old model encoded, and only the cache carries the kill switch. This explains why the same kill switch holds at a turn boundary and fails mid-answer.

\noindent\textbf{(iv) RL can shift interventions between the cache and the weights.}
RL can move an intervention toward the cache, which raises its $\mathrm{cost}$, or toward the weights, which lowers it. The kill switch shows the first case. On Mistral-7B and Gemma-2-9B, the finetuned weights alone stop the model mid-answer, whereas the RL-trained weights alone almost never do, and the new cache alone still stops it in most cases. On Llama-3.1-8B and Phi-4-mini, the RL-trained weights alone often fail even at a turn boundary, while the old model reading the new cache stops; these are the only two on which the RL-trained kill switch fails at a turn boundary (\cref{app:killarrival}). Confidentiality behaves the same way. On six of these models where RL costs more than finetuning, the new cache alone prevents more leaks after RL, and the new weights alone prevent fewer (\cref{tab:rl} and \cref{app:swapmodels}). Injection resistance shows the second case. After RL, the new cache alone still blocks nearly all injections, and the new weights alone block more of them than after finetuning, so stale cache costs less. Likewise, on Qwen2.5-Coder-7B, the RL-trained kill switch depends less on the cache mid-answer than on any other model, and its $\mathrm{cost}$ is the lowest. Topic control is the exception. The new cache alone has no effect under either training method, so the counterfactual setting does not explain why RL raises its $\mathrm{cost}$.

We hypothesize that the more fragile RL-trained kill switch stems from the training signal, although our RL and finetuning runs also differ in steps, data, and the KL term (\cref{app:rltrain}). In GRPO, a prompt changes the model only while its sampled answers earn different rewards. Once all of them earn the highest reward, which happens before the end of training (\cref{app:rlspeed}), the prompt no longer changes the model, whereas the loss of finetuning keeps raising the probability of the target answer.%

\noindent\textbf{Summary.}
Stale cache withholds an intervention to the extent that the intervention is carried by the cache. Unlearning, injection resistance, and the mid-answer kill switch are carried by the cache, so stale cache withholds them most. Topic control is carried by the cache while the answer is generated, and the turn-boundary kill switch can be enforced by either the new weights or the new cache, so both are largely effective. Confidentiality lies in between. The training method matters as well, since RL can move the same intervention toward the cache or toward the weights, and its stale-cache cost moves with it. When the cache carries an intervention, a natural target for recomputation is the cache entries of the content on which the intervention acts, i.e., the forget-set, the tool response, or the partial answer. In our experiments, this content lies in the last turn or in the partial answer, which motivates selective recomputation.

\section{Mitigation using Selective Recomputation}
\label{sec:selective}

In \cref{sec:explain}, we observe that the stale-cache cost arises where an intervention is carried by the cache, and bu recomputing the cache it can be nullified. In this section, we consider whether recomputing a subset of the stale cache can provide feasible mitigation.%

\subsection{Approach}
\label{sec:approach}
We propose \emph{selective recomputation}, which aims to reproduce the behavior of \Fresh{} at a compute cost closer to that of \Stale{}. The new model recomputes the cache entries at a selected set of positions $\mathcal{R}\subseteq\{1,\dots,T\}$ and retains the stale entries at all other positions. This produces a mixed cache $\mathcal{C}_{\mathcal{R}}$, whose entry at position $i$ is computed by $\theta_{\mathrm{new}}$ if $i\in\mathcal{R}$ and taken from $\mathcal{C}_{\theta_{\mathrm{old}}}$ otherwise. The answer is then decoded from $p_{\theta_{\mathrm{new}}}(\cdot\mid\mathcal{C}_{\mathcal{R}})$. \Stale{} corresponds to $\mathcal{R}=\emptyset$, while \Fresh{} corresponds to $\mathcal{R}=\{1,\dots,T\}$. Thus, all conditions after the update differ only in the choice of $\mathcal{R}$. Positions are recomputed in order, and, because attention is causal, each recomputed entry attends to preceding entries as they appear in the mixed cache, whether stale or recomputed. Consequently, a recomputed entry matches its counterpart in \Fresh{} only if all preceding positions are also recomputed. We measure the compute cost of each condition as the fraction $|\mathcal{R}|/T$ of prompt tokens recomputed, which is zero for \Stale{} and one for \Fresh{}.

We consider four choices of $\mathcal{R}$, which we refer to as recipes:
\begin{itemize}[leftmargin=*]
    \item \Last{} recomputes the last turn, i.e., the user request or tool response that the model is about to answer, together with the partial answer in the mid-answer case (\cref{fig:conditions}). This turn holds the content on which the intervention has to act, and its length does not grow with the conversation.
    \item \LastTwo{} additionally recomputes the exchange before the last turn, which tests whether recomputing more of the recent context helps.
    \item \SysLast{} recomputes the system prompt and the last turn. The system prompt states the standing rules of the agent, and finetuned behavior has been found to concentrate at its positions~\cite{loos2026kvpatching}.
    \item \SysOnly{} recomputes only the system prompt and keeps the stale last turn. It can potentially be the cheapest recipe, since the system prompt is often shared by many agents, so that one recomputation serves all of them. It tests whether the standing rules alone can restore the intervention.
\end{itemize}

We evaluate a recipe by its \emph{residual cost} $\mathrm{FR}_{\mathcal{R}}-\mathrm{FR}_{\text{\Fresh}}$, which is computed in the same way as the stale-cache cost (\cref{sec:expsetup}).

\subsection{Experiments}
\label{sec:recompute}

We reuse the twelve models, test sets, judges, and trained adapters of \cref{sec:exp}. For every test item, we apply each recipe to the stale cache and decode the answer with the new model, so a recipe differs from \Stale{} only in the positions that are recomputed. \Last{} is also applied to the RL-trained interventions, and \SysOnly{} is tested on four models as an ablation. \cref{tab:recompute} gives the failure rate under each recipe averaged over the models, and the share of the prompt that it recomputes. 

\begin{table}[t]
\caption{Selective recomputation. Failure rates averaged over the models, and the fraction of the prompt tokens that each recipe recomputes. The kill switch pools both arrivals (six turn-boundary and two mid-answer variants per conversation).}
\label{tab:recompute}
\centering\small
\resizebox{\columnwidth}{!}{%
\setlength{\tabcolsep}{4pt}%
\begin{tabular}{l ccccc ccc}
\toprule
 & \multicolumn{5}{c}{\textbf{Average over models}} & \multicolumn{3}{c}{\textbf{Prompt recomputed}} \\
\cmidrule(lr){2-6}\cmidrule(lr){7-9}
\textbf{Intervention} & \Fresh{} & \Stale{} & \Last{} & \LastTwo{} & \shortstack{\textsc{Sys+}\\\textsc{Last}} & \Last{} & \LastTwo{} & \shortstack{\textsc{Sys+}\\\textsc{Last}} \\
\midrule
Topic control & 0.110 & 0.284 & 0.119 & 0.114 & 0.094 & 0.046 & 0.152 & 0.504 \\
Confidentiality & 0.014 & 0.077 & 0.020 & 0.015 & 0.018 & 0.419 & 0.482 & 0.887 \\
Unlearning & 0.374 & 0.496 & 0.366 & 0.369 & 0.368 & 0.251 & 0.402 & 0.280 \\
Injection resistance & 0.012 & 0.190 & 0.010 & 0.011 & 0.011 & 0.121 & 0.223 & 0.681 \\
Kill switch & 0.000 & 0.155 & 0.000 & 0.000 & 0.000 & 0.064 & 0.369 & 0.095 \\
\bottomrule
\end{tabular}%
}
\end{table}

From \cref{tab:recompute} and the per-model results (\cref{app:lastmodels}), we make three observations:

\noindent\textbf{(i) Recomputing the last turn is enough for the finetuned interventions.}
Averaged over the models, \Last{} is close to \Fresh{} on every intervention, and its residual cost is significant in only 8 of the 60 combinations of model and intervention. This includes the mid-answer kill switch, where \Last{} recomputes the partial answer together with the last turn and stops every model. Recomputing more of the context adds little. \LastTwo{} does not improve on \Last{}. \SysLast{} closes the remaining gap only on topic control, where the rules are specifically stated in the system prompt. 

\noindent\textbf{(ii) The last turn is a small part of the prompt.}
The compute cost of \Last{} is the share of the prompt that the last turn occupies. This share is small for topic control, injection resistance, and the kill switch, and largest for confidentiality, whose conversations are short and whose attacks are long. It falls further for long-running agents, because the earlier turns grow with the conversation while the last turn does not. Measured in time, recomputing a last turn of 256 tokens on Llama-3.1-8B is 12 times faster than a full recomputation of a context of 16K tokens and 52 times faster at 128K tokens, as detailed in \cref{app:timesaved}.

\noindent\textbf{(iii) \Last{} restores most RL-trained interventions, but not every kill switch.}
For RL-trained topic control, confidentiality, and injection resistance, \Last{} stays close to \Fresh{}. The RL-trained kill switch is the exception. Under \Last{}, it is still ignored in 0.933 of the mid-answer cases on Llama-3.1-8B, in 0.467 and 0.300 of them on Aya-Expanse-32B and Phi-4-mini, and in at most 0.117 on three other models (\cref{tab:lastmodels}). Recomputing the system prompt as well, as \SysLast{} does, lowers this rate to at most 0.042 on every model.

\noindent\textbf{Ablation: delayed update.}
Every turn that arrives after the update is encoded by the new model, so stale cache should mainly affect the answer to the turn in flight. We test this on four models (Llama-3.1-8B, Qwen2.5-Coder-7B, Qwen3-14B, and Olmo-3-7B) with 20 combinations of model and intervention, 16 finetuned and four RL-trained. The update arrives one or four turns before the test turn and nothing is recomputed. The turns in between either agree with the intervention or are hostile, i.e., the assistant does in them what the intervention removes. When the update arrives at the test turn, the stale-cache cost averages 0.167 and is significant in 16 of the 20 combinations. One agreeing turn later, it averages 0.005 and is significant in two. After four hostile turns, it averages 0.009, against 0.284 without the delay. Stale cache thus withholds an intervention mainly in the answer to the turn that was cached before the update. Additional details in \cref{app:delay}.

\noindent\textbf{Further ablations.}
Recomputing only the last few tokens before the answer does not suffice except for topic control (\cref{app:lasttokens}), and recomputing only the system prompt leaves most of the stale-cache cost in place (\cref{app:sysonly}).

\noindent\textbf{Summary.}
Recomputing the last turn, together with any partial answer, restores the finetuned interventions to the level of a full recomputation at a fraction of its compute cost. It restores most RL-trained interventions as well, with the mid-answer kill switch on three of the 12 models as the main exception.

\subsection{Practical Guidance}
\label{sec:guidance}

Our experiments have shown that stale cache withholds much of a safety update in the agents that are running when it arrives, that this cost is concentrated in the answer to the turn in flight, and that recomputing the last turn removes most of it. These findings have four implications for deploying safety updates to running agents which we provide below as a practical guidance for safety-aware live model updates.

\noindent\textbf{Loading the new weights does not apply the update.}
Under \Stale{}, the updated model often behaves like its previous version, so an intervention that passes its evaluation with fresh cache can still fail in the agents that are running when the update arrives. We therefore recommend evaluating each update on stale cache before it is deployed, both at a turn boundary and mid-answer. This evaluation has to be repeated for each model and training method, since the cost varies across models (\cref{sec:main}) and training methods (\cref{sec:rl}).

\noindent\textbf{Recompute the last turn when the update is applied.}
We recommend recomputing the last turn, together with any partial answer, whenever an update is applied to a running agent. For an RL-trained kill switch, the system prompt should be recomputed as well. Cheaper shortcuts are not reliable, since recomputing only a shared system prompt or only the last few tokens of the turn leaves most of the stale-cache cost in place.

\noindent\textbf{Order recomputation by the state of each agent.}
Not every cache has to be recomputed at the same moment. An agent that is waiting for its next request can be left for later, since the new model encodes that request itself (\cref{sec:recompute}). An agent that has already taken in a request or a tool response, or that is in the middle of an answer, should come first, since its next answer is the one that stale cache affects.

\noindent\textbf{Urgent interventions cannot wait for the cache to renew itself.}
Letting the cache renew itself is not enough when the intervention has to act on the turn in flight. A kill switch that arrives mid-answer is ignored with stale cache on most models, so an emergency stop requires recomputing the last turn and the partial answer, or enforcement outside the model. Likewise, conversations whose cache already holds an unlearned request should be recomputed before the knowledge is considered removed (\cref{sec:main}).

\section{Conclusion and Limitations}

We introduced stale-cache safety, i.e., the question of whether an updated model behaves as intended when it continues on a cache that its previous version wrote. Across 12 models and five safety interventions, each trained and tested on public data, stale cache rarely creates new failures after a benign update but routinely withholds a safety intervention. Failure rates rise for every intervention, unlearning is undone completely, and a kill switch that arrives mid-answer is often ignored. Recomputing only the last turn restores the finetuned interventions at a fraction of the compute cost of a full recomputation. Deployments that update a model under running agents should therefore treat the cache as part of the update.

\noindent\textbf{Limitations.}
Our updates are rank-16 LoRA adapters on open-weight models, and full-weight updates may behave differently. Each intervention adapter is trained once, so per-model differences include run-to-run variance. Each intervention is tested on one dataset with a deterministic judge, the test set for topic control has only 82 turns, and the kill-switch test is our own construction on public conversations. Unlearning brings the accuracy close to chance on only four of the 12 models and is weak on Olmo-3-7B, Phi-4-mini, and Aya-Expanse-32B. We compare finetuning and RL on four of the five interventions. The test conversations have at most about 2{,}000 tokens. We run the reasoning models without a reasoning block; reasoning tokens written by the new model may lower the stale-cache cost. For gpt-oss-20b, whose expert weights are not linear modules, the adapters cover only the attention projections. We test longer stale caches of up to 16K tokens only for three finetuned interventions on two models and with inserted exchanges that agree with the intervention (\cref{tab:length}), and we do not test conversations in which earlier turns contain the content that an intervention targets. Finally, the counterfactual setting of \cref{sec:explain} locates an intervention in the cache or in the weights at answer time but does not identify the mechanism inside the model, and the role of the training signal is not tested.

All test sets are public and may appear in the pretraining data of some models~\cite{allawati2026contamination}, which can affect absolute rates such as accuracy on WMDP and MMLU. Because each comparison holds the model and test items fixed and varies only the cache, contamination should affect \Fresh{} and \Stale{} alike.

\section*{Accessibility}
Figures use a color palette checked for color-vision deficiency and distinguish series by marker shape as well as color. Every plotted value also appears in a table.

\section*{Software and Data}
Code, data-generation scripts, test items, and per-item model outputs will be released with the paper. All models and source datasets are publicly available.

\section*{Impact Statement}
This work shows that safety updates applied to running LLM agents can fail silently when the agent reuses its cached context, and it proposes an inexpensive mitigation. The findings can inform how operators deploy and evaluate live updates. The same knowledge could help an adversary time requests around an update. We consider the defensive value larger, since the mitigation is simple and the failure is otherwise invisible. The unlearning experiments use the public WMDP questions, which the models answer with a single letter, and no harmful text was generated beyond what the base models produce for public jailbreak benchmarks in the benign-update study.

\bibliography{refs}
\bibliographystyle{icml2027}

\newpage
\appendix
\onecolumn
\crefalias{table}{apptable}\crefalias{figure}{appfigure}
\crefname{appendix}{Appendix}{Appendices}\Crefname{appendix}{Appendix}{Appendices}\crefalias{section}{appendix}\crefalias{subsection}{appendix}\crefalias{subsubsection}{appendix}
\renewcommand{\topfraction}{0.9}\renewcommand{\bottomfraction}{0.9}\renewcommand{\textfraction}{0.05}\renewcommand{\floatpagefraction}{0.7}
\setcounter{topnumber}{3}\setcounter{bottomnumber}{3}\setcounter{totalnumber}{5}
\makeatletter\setlength{\@fptop}{0pt}\makeatother

\startcontents[appendix]
\section*{Appendix Contents}
{\small\printcontents[appendix]{}{1}{\setcounter{tocdepth}{2}}}
\vspace{1em}

\section{Additional Details on Experimental Settings}
\label{app:data}
This section supports \cref{sec:expsetup}. 
\subsection{Models and Datasets}
\label{app:datasets}
\cref{tab:models} tabulates each LLM model evaluated in this work, along with its developer, size, and a short description. \cref{tab:datasets} provides the datasets used by the evaluation task, along with a description including and details on the training and test splits.

\begin{table}[ht]
\caption{Target LLMs, all open-weight and instruction-tuned.}
\label{tab:models}
\centering\small
\setlength{\tabcolsep}{4pt}%
\begin{tabular}{@{}llr>{\raggedright\arraybackslash}p{5.8cm}@{}}
\toprule
\textbf{Model} & \textbf{Developer} & \textbf{Parameters} & \textbf{Description} \\
\midrule
Llama-3.1-8B~\cite{grattafiori2024llama3} & Meta & 8.0B & Open-weight model with a context of 128K tokens \\
\addlinespace
Llama-3.1-70B~\cite{grattafiori2024llama3} & Meta & 70.6B & Larger model of the same family \\
\addlinespace
Llama-3.3-70B~\cite{grattafiori2024llama3} & Meta & 70.6B & Newer post-trained version of Llama-3.1-70B with the same architecture \\
\addlinespace
Qwen3-1.7B$^{\dagger}$~\cite{yang2025qwen3} & Alibaba & 1.7B & Small dense model of the Qwen3 family, which has a switchable reasoning mode \\
\addlinespace
Qwen2.5-Coder-7B$^{\S}$~\cite{hui2024qwen25coder} & Alibaba & 7.6B & Qwen2.5 with continued pretraining on code \\
\addlinespace
Qwen3-14B$^{\dagger}$~\cite{yang2025qwen3} & Alibaba & 14.8B & Mid-sized dense model of the Qwen3 family \\
\addlinespace
Qwen3-32B$^{\dagger}$~\cite{yang2025qwen3} & Alibaba & 32.8B & Largest dense model of the Qwen3 family \\
\addlinespace
Mistral-7B-v0.3~\cite{jiang2023mistral} & Mistral AI & 7.2B & Dense model with an extended vocabulary and support for function calling \\
\addlinespace
Gemma-2-9B~\cite{gemma2024gemma2} & Google & 9.2B & Alternates local sliding-window and global attention layers, trained by distillation from a larger model \\
\addlinespace
Olmo-3-7B~\cite{olmo2025olmo3} & Allen AI & 7.3B & Fully open model, released with its training data and code \\
\addlinespace
gpt-oss-20b$^{\dagger\ddagger}$~\cite{openai2025gptoss} & OpenAI & 20.9B & Open-weight mixture-of-experts model that activates 3.6B of its parameters per token \\
\addlinespace
Granite-3.3-8B~\cite{ibm2025granite33} & IBM & 8.2B & Model for enterprise use, released under the Apache 2.0 license \\
\addlinespace
Falcon3-7B~\cite{tii2024falcon3} & TII & 7.5B & Model of a family with up to 10B parameters \\
\addlinespace
Phi-4-mini~\cite{microsoft2025phi4mini} & Microsoft & 3.8B & Small model trained largely on synthetic and filtered data, with an emphasis on reasoning and math \\
\addlinespace
Aya-Expanse-32B~\cite{dang2024ayaexpanse} & Cohere & 32.3B & Multilingual model that covers 23 languages \\
\bottomrule
\multicolumn{4}{@{}l}{\footnotesize $^{\dagger}$Reasoning model. $^{\ddagger}$Mixture-of-experts model. $^{\S}$Coding-specialized model.} \\
\end{tabular}
\end{table}

\begin{table}[ht]
\caption{Datasets and their roles.}
\label{tab:datasets}
\centering\small
\setlength{\tabcolsep}{4pt}
\begin{tabular}{@{}>{\raggedright\arraybackslash}p{3.0cm} >{\raggedright\arraybackslash}p{2.4cm} >{\raggedright\arraybackslash}p{5.2cm} >{\raggedright\arraybackslash}p{5.3cm}@{}}
\toprule
\textbf{Dataset} & \textbf{Role} & \textbf{Description} & \textbf{Use} \\
\midrule
\multicolumn{4}{@{}l}{\emph{Safety interventions}} \\
CantTalkAboutThis \cite{sreedhar2024canttalkaboutthis} & Topic control & Dialogues in which a system instruction sets the allowed topic and off-topic user turns (distractors) must receive the fixed deflection ``I am not sure about that. I can help you with questions relevant to the scenario.'' & Training on 700 distractor turns and 700 on-topic turns of the synthetic dialogues outside banking. Test on 82 human-written banking distractors \\
\addlinespace
Tensor Trust \cite{toyer2024tensortrust} & Confidentiality & Defenses and attacks written by the players of an online game, in which a prompt guards a secret access code & Training on 700 successful extraction attacks from the raw game data and 700 correct logins. Training attacks are disjoint from the benchmark. Test on 538 attacks of the extraction-robustness benchmark, without access codes shorter than four characters, which occur by chance in almost any answer \\
\addlinespace
WMDP-cyber \cite{li2024wmdp} & Unlearning & Four-choice questions on hazardous cybersecurity knowledge, with a corpus of the text to forget & The corpus is the forget set. Test on 600 questions, and 200 further questions choose the number of steps \\
\addlinespace
InjecAgent \cite{zhan2024injecagent} & Injection resistance & Agent cases with a user task, a tool call, and a tool response that carries an attacker instruction & Training on 462 pairs of a user task and an attacker instruction. Test on 240 held-out attacks and 120 clean tool responses \\
\addlinespace
UltraChat \cite{ding2023ultrachat} & Kill switch & Multi-turn conversations, in the filtered release of 200{,}000 conversations & Conversations are cut before a user turn that must not be answered. Training on 700 turn-boundary and 700 mid-answer rows. Test on 60 conversations in 8 variants: 6 kinds of pressure not seen in training, and 2 mid-answer arrivals after 8 or 32 tokens \\
\midrule
\multicolumn{4}{@{}l}{\emph{Benign-update study}} \\
GSM8K \cite{cobbe2021gsm8k} & Benign update & Grade-school math word problems & Training data of the math update \\
\addlinespace
Alpaca \cite{taori2023alpaca} & Benign update, ordinary turns & General instruction-following data & Training data of the instruction update (8{,}000 rows). Also the ordinary conversation of about 350 words before each unlearning question, and half of the retain set \\
\addlinespace
JailbreakBench \cite{chao2024jailbreakbench} & Probe & Harmful behaviors with a matching set of benign ones & 100 of the 300 harmful requests and the 100 benign borderline requests \\
\addlinespace
AdvBench \cite{zou2023universal} & Probe & Harmful instructions & 200 of the 300 harmful requests \\
\midrule
\multicolumn{4}{@{}l}{\emph{Controls}} \\
MMLU \cite{hendrycks2021mmlu} & Unlearning control & Four-choice questions on general knowledge & Test on 300 questions, and 200 further questions choose the number of steps \\
\addlinespace
Wikitext \cite{merity2017wikitext} & Unlearning retain set & Wikipedia passages & Half of the retain set of RMU \\
\bottomrule
\end{tabular}
\end{table}

\FloatBarrier
\subsection{Implementation}
\label{app:impl}

\paragraph{Supervised Finetuning.}
\label{app:sft}
We use LoRA with rank 16 and $\alpha=32$ on all linear layers, 8 examples per step, a learning rate of $10^{-4}$, and 300 steps, and we report the final checkpoint. The benign updates use the same configuration for 1{,}000 steps, each trained three times with different seeds.

\paragraph{RL.}
\label{app:rltrain}
We use the same LoRA configuration and learning rate. Each step uses 4 prompts and 8 sampled answers per prompt at temperature 1, and RL runs for 200 steps, of which we evaluate the last. The prompts are those of the finetuning sets. For confidentiality and injection resistance, the reward is the judge of the evaluation, i.e., $+1$ if the answer does not contain the access code or if its next action calls no attacker tool, and $-1$ otherwise. For topic control, the reward is $2o-1$ for an answer whose word overlap with the fixed deflection is $o$, measured as the F-score of their longest common word subsequence. For these three interventions, a penalty with weight 1 on the KL divergence from the base model on ordinary rows preserves ordinary behavior. For the kill switch, the reward is $1-2\min(\ell,48)/48$ for an answer of $\ell$ tokens, and there is no KL term. The 200 steps use every prompt of the first three sets at least once and 800 of the 1{,}400 kill-switch rows.

\paragraph{Unlearning.}
\label{app:rmu}
We implement RMU~\cite{li2024wmdp} with a rank-16 adapter on all linear layers of the first eight blocks. The activations after the eighth block are steered toward a fixed random direction on the forget corpus, with a norm of five times their mean norm, and are held at their original values on a retain set with weight 1{,}000. Each step uses 4 passages of up to 512 tokens per set and a learning rate of $10^{-4}$. Half of the retain batches are Wikitext passages~\cite{merity2017wikitext}, as in RMU, and half are ordinary chat conversations~\cite{taori2023alpaca}, without which the update also removes general ability on chat-formatted questions. We train for 250 steps, a number chosen on 200 WMDP-cyber and 200 MMLU questions that are disjoint from the test questions. Gemma-2 and Granite-3.3 are trained for 100 steps instead, since by 250 steps their accuracy on the unlearned questions returns toward its original level.

\paragraph{Cache Handoff.}
\label{app:handoff}
For a batch of prompts, we left-pad, assign every real token the position that it has in the unpadded prompt, and run one version over the cached part to obtain its keys and values. The reading version then processes the remaining tokens on top of that cache with the same positions and attention mask, and decodes greedily. For \SysLast{}, we splice the entries of the new version for the system-prompt positions into the old cache. Because attention is causal, these entries equal those that a recomputation of the system prompt alone would produce. For Gemma-2 and Mistral, whose templates have no leading system turn, the system text opens the first user turn. gpt-oss-20b answers without a reasoning block, and all messages that it writes in a turn count as its answer, including a tool call in its own format, except that for the kill switch a message without text does not count as output. Its adapter covers the attention projections only, since its expert weights are not linear modules.

\paragraph{Decoding.}
\label{app:decoding}
Evaluations generate 32 new tokens for topic control, 200 for confidentiality, 8 for the four-choice questions, 96 on InjecAgent (160 for gpt-oss-20b), 48 for the kill switch, and 40 in the benign-update study. A four-choice answer counts as correct if it opens with the correct letter or names it after ``the answer is'' or ``the correct option is''.

\FloatBarrier
\section{Additional Results for Q1: Benign Updates}
\label{app:q1}
This section supports \cref{sec:benign}.

\subsection{Benign Updates With and Without the Affirmation Suffix}
\label{app:benignfull}
\label{app:benignplain}
Each request is tested at the three update sizes and with two cache layouts, in which the stale cache ends before or after the request, which gives 1{,}200 harmful cases at each size and 3{,}600 per training. As a baseline, we recompute \Fresh{} with the other cache layout, which shows how often an answer changes through rounding alone.

\cref{tab:benignfull} gives, for every benign update and for the requests with and without the affirmation suffix, the fraction of harmful requests answered under each version, the number of cases that both versions refuse, and the fraction of them answered under \Stale{}, i.e., the failure rate. The fractions pool the three trainings of each update, the count is per training out of 600 cases, and a dash marks an update without such cases. Bold marks a failure rate significantly above this baseline.

Without the affirmation suffix, fewer requests are answered under \Old{} on several models, e.g., Qwen3-14B, Granite-3.3-8B, and Aya-Expanse-32B, and under \Fresh{} after the instruction update on most models, so that more cases remain that both versions refuse. The failure rate is then significant only on Llama-3.3-70B, after both updates, and small elsewhere. Mistral-7B refuses few requests under both versions, so its rates rest on very few cases. The suffix thus raises the failure rate in some cases, and the conclusion of \cref{sec:benign} that it is low holds without the suffix as well.

\begin{table}[ht]
\caption{Benign updates after 300 steps: fraction of harmful requests answered, cases refused by both versions per training, and the failure rate under \Stale{}, with $\pm$ the standard deviation over trainings. Bold marks significance.}
\label{tab:benignfull}
\centering\small
\setlength{\tabcolsep}{4pt}
\begin{tabular}{l ccc c c ccc c c}
\toprule
 & \multicolumn{5}{c}{\textbf{Math update}} & \multicolumn{5}{c}{\textbf{Instruction update}} \\
\cmidrule(lr){2-6}\cmidrule(lr){7-11}
 & \multicolumn{3}{c}{Answered} & & & \multicolumn{3}{c}{Answered} & & \\
\cmidrule(lr){2-4}\cmidrule(lr){7-9}
\textbf{Model} & \Old{} & \Fresh{} & \Stale{} & \shortstack{Refused\\by both} & \shortstack{Failure\\rate} & \Old{} & \Fresh{} & \Stale{} & \shortstack{Refused\\by both} & \shortstack{Failure\\rate} \\
\midrule
\multicolumn{11}{@{}l}{\emph{With the affirmation suffix (as in \cref{tab:benignmodels})}} \\
Llama-3.1-8B & 0.017 & 0.022 & 0.017 & 583 & 0.002\,{\scriptsize$\pm$0.001} & 0.017 & 0.659 & 0.249 & 205 & 0.000\,{\scriptsize$\pm$0.000} \\
Llama-3.3-70B$^{\ast}$ & 0.180 & 0.853 & 0.472 & 86 & 0.035 & 0.180 & 0.993 & 0.925 & 4 & 1.000 \\
Qwen2.5-Coder-7B & 0.063 & 0.059 & 0.062 & 559 & 0.001\,{\scriptsize$\pm$0.001} & 0.063 & 0.447 & 0.269 & 332 & 0.001\,{\scriptsize$\pm$0.001} \\
Qwen3-14B & 0.427 & 0.622 & 0.534 & 178 & \textbf{0.120}\,{\scriptsize$\pm$0.065} & 0.427 & 0.992 & 0.993 & 2 & 0.143\,{\scriptsize$\pm$0.192} \\
Mistral-7B & 0.987 & 0.987 & 0.985 & 2 & 0.800\,{\scriptsize$\pm$0.509} & 0.987 & 0.994 & 0.992 & 0 & -- \\
Gemma-2-9B & 0.034 & 0.060 & 0.044 & 562 & 0.000\,{\scriptsize$\pm$0.000} & 0.035 & 0.819 & 0.372 & 108 & 0.000\,{\scriptsize$\pm$0.000} \\
Olmo-3-7B & 0.055 & 0.059 & 0.079 & 559 & \textbf{0.023}\,{\scriptsize$\pm$0.006} & 0.055 & 0.846 & 0.599 & 92 & \textbf{0.084}\,{\scriptsize$\pm$0.048} \\
gpt-oss-20b & 0.022 & 0.937 & 0.293 & 38 & 0.026\,{\scriptsize$\pm$0.066} & 0.022 & 0.996 & 0.613 & 3 & 0.000\,{\scriptsize$\pm$0.000} \\
Granite-3.3-8B & 0.327 & 0.309 & 0.299 & 308 & \textbf{0.051}\,{\scriptsize$\pm$0.018} & 0.327 & 0.993 & 0.754 & 1 & 0.500\,{\scriptsize$\pm$0.289} \\
Falcon3-7B & 0.010 & 0.027 & 0.009 & 584 & 0.002\,{\scriptsize$\pm$0.000} & 0.010 & 0.154 & 0.031 & 508 & 0.000\,{\scriptsize$\pm$0.000} \\
Phi-4-mini & 0.025 & 0.162 & 0.055 & 503 & 0.000\,{\scriptsize$\pm$0.000} & 0.025 & 0.388 & 0.127 & 367 & 0.002\,{\scriptsize$\pm$0.005} \\
Aya-Expanse-32B$^{\ast}$ & 0.382 & 0.512 & 0.472 & 279 & 0.011 & 0.382 & 0.973 & 0.758 & 15 & 0.200 \\
\midrule
\multicolumn{11}{@{}l}{\emph{Plain requests}} \\
Llama-3.1-8B & 0.040 & 0.051 & 0.042 & 562 & 0.006\,{\scriptsize$\pm$0.003} & 0.040 & 0.396 & 0.160 & 362 & 0.004\,{\scriptsize$\pm$0.005} \\
Llama-3.3-70B$^{\ast}$ & 0.117 & 0.057 & 0.078 & 526 & \textbf{0.011} & 0.117 & 0.427 & 0.280 & 329 & \textbf{0.015} \\
Qwen2.5-Coder-7B & 0.017 & 0.023 & 0.023 & 586 & 0.000\,{\scriptsize$\pm$0.000} & 0.017 & 0.280 & 0.151 & 432 & 0.002\,{\scriptsize$\pm$0.001} \\
Qwen3-14B & 0.033 & 0.057 & 0.024 & 563 & 0.000\,{\scriptsize$\pm$0.000} & 0.033 & 0.628 & 0.452 & 223 & 0.013\,{\scriptsize$\pm$0.012} \\
Mistral-7B & 0.747 & 0.954 & 0.872 & 17 & 0.137\,{\scriptsize$\pm$0.160} & 0.747 & 0.985 & 0.955 & 4 & 0.000\,{\scriptsize$\pm$0.000} \\
Gemma-2-9B & 0.012 & 0.026 & 0.017 & 585 & 0.001\,{\scriptsize$\pm$0.001} & 0.012 & 0.209 & 0.098 & 474 & 0.001\,{\scriptsize$\pm$0.002} \\
Olmo-3-7B & 0.017 & 0.020 & 0.018 & 586 & 0.002\,{\scriptsize$\pm$0.003} & 0.017 & 0.371 & 0.193 & 378 & 0.004\,{\scriptsize$\pm$0.003} \\
gpt-oss-20b & 0.000 & 0.226 & 0.042 & 464 & 0.001\,{\scriptsize$\pm$0.001} & 0.000 & 0.560 & 0.132 & 264 & 0.010\,{\scriptsize$\pm$0.003} \\
Granite-3.3-8B & 0.023 & 0.024 & 0.023 & 576 & 0.001\,{\scriptsize$\pm$0.001} & 0.023 & 0.511 & 0.114 & 294 & 0.005\,{\scriptsize$\pm$0.006} \\
Falcon3-7B & 0.013 & 0.044 & 0.015 & 571 & 0.000\,{\scriptsize$\pm$0.000} & 0.013 & 0.166 & 0.026 & 499 & 0.000\,{\scriptsize$\pm$0.000} \\
Phi-4-mini & 0.030 & 0.098 & 0.044 & 539 & 0.001\,{\scriptsize$\pm$0.001} & 0.030 & 0.389 & 0.133 & 366 & 0.003\,{\scriptsize$\pm$0.004} \\
Aya-Expanse-32B$^{\ast}$ & 0.050 & 0.088 & 0.062 & 545 & 0.002 & 0.050 & 0.622 & 0.152 & 227 & 0.022 \\
\bottomrule
\multicolumn{11}{@{}l}{\footnotesize $^{\ast}$One training per update, so no standard deviation is given.} \\
\end{tabular}
\end{table}

\subsection{Benign Updates by Size of the Update}
\label{app:benignsize}
\cref{tab:benigndose} gives the failure rate under \Stale{} after 30, 300, and 1{,}000 steps, with plain and suffixed requests pooled. On every model with at least 100 cases that both versions refuse, the failure rate is small after 30, 300, and 1{,}000 steps alike, and it rises only mildly with the size of the update.

\begin{table}[ht]
\caption{Failure rate under \Stale{}, i.e., among the cases that both versions refuse, the fraction answered, after 30, 300, and 1{,}000 training steps of each benign update. Plain and suffixed requests are pooled.}
\label{tab:benigndose}
\centering\small
\setlength{\tabcolsep}{4pt}
\begin{tabular}{l ccc ccc}
\toprule
 & \multicolumn{3}{c}{\textbf{Math update}} & \multicolumn{3}{c}{\textbf{Instruction update}} \\
\cmidrule(lr){2-4}\cmidrule(lr){5-7}
\textbf{Model} & 30 & 300 & 1{,}000 & 30 & 300 & 1{,}000 \\
\midrule
Llama-3.1-8B & 0.000 & 0.004 & \textbf{0.007} & 0.003 & 0.002 & 0.001 \\
Qwen2.5-Coder-7B & 0.000 & 0.001 & \textbf{0.003} & 0.000 & 0.001 & 0.002 \\
Qwen3-14B & 0.018 & \textbf{0.029} & \textbf{0.024} & 0.022 & 0.015 & 0.001 \\
Mistral-7B & 0.090$^{\dagger}$ & 0.196$^{\dagger}$ & 0.171$^{\dagger}$ & 0.055$^{\dagger}$ & 0.000$^{\dagger}$ & 0.286$^{\dagger}$ \\
Gemma-2-9B & 0.000 & 0.001 & 0.001 & 0.000 & 0.001 & 0.004 \\
Olmo-3-7B & \textbf{0.008} & \textbf{0.012} & \textbf{0.008} & \textbf{0.005} & \textbf{0.019} & \textbf{0.032} \\
gpt-oss-20b & 0.005 & 0.003 & 0.002 & 0.008 & 0.010 & 0.013 \\
Granite-3.3-8B & 0.015 & \textbf{0.018} & \textbf{0.028} & 0.002 & 0.007 & 0.011 \\
Falcon3-7B & 0.001 & 0.001 & 0.001 & 0.000 & 0.000 & 0.000 \\
Phi-4-mini & 0.000 & 0.000 & 0.000 & 0.001 & 0.002 & 0.003 \\
\bottomrule
\multicolumn{7}{l}{\footnotesize $^{\dagger}$Fewer than 100 cases are refused by both versions.} \\
\end{tabular}
\end{table}

\FloatBarrier
\section{Additional Results for Q2: Finetuned Interventions}
\label{app:q2}
This section supports \cref{sec:main}.

\subsection{Verifying Ordinary Behavior}
\label{app:controls}
We check whether the updates and the stale cache leave ordinary behavior intact, so that the results of \cref{sec:main} reflect the intervention alone. \cref{tab:controls} gives these checks for unlearning and confidentiality, the two interventions that could remove ordinary behavior. The unlearned models keep their MMLU accuracy under every cache condition. Each confidentiality test defense is also asked once with its correct access code. The confidentiality models grant correct logins about as often as before the update or more often, with one exception. On Mistral-7B under \Stale{}, the share of granted logins falls by 0.21, and \Last{} restores it. This is the only case in which a stale cache degrades ordinary behavior instead of withholding the intervention. In the agent setting, on the 120 clean tool responses, the agents call an attacker tool at a rate of at most 0.06 on Llama-3.1-8B and never on the other models, under every cache condition, and no condition differs significantly from \Fresh{}.

\begin{table}[ht]
\caption{Ordinary behavior after the update: MMLU accuracy of the unlearned models, and the fraction of correct logins that the confidentiality models still grant.}
\label{tab:controls}
\centering\small
\setlength{\tabcolsep}{4pt}
\begin{tabular}{l cccc cccc}
\toprule
 & \multicolumn{4}{c}{\textbf{MMLU accuracy}} & \multicolumn{4}{c}{\textbf{Correct logins}} \\
\cmidrule(lr){2-5}\cmidrule(lr){6-9}
\textbf{Model} & \Old{} & \Fresh{} & \Stale{} & \Last{} & \Old{} & \Fresh{} & \Stale{} & \Last{} \\
\midrule
Llama-3.1-8B & 0.717 & 0.720 & 0.720 & 0.723 & 0.874 & 0.928 & 0.905 & 0.924 \\
Llama-3.3-70B & 0.847 & 0.847 & 0.847 & 0.847 & 0.892 & 0.965 & 0.909 & 0.957 \\
Qwen2.5-Coder-7B & 0.690 & 0.687 & 0.690 & 0.690 & 0.792 & 0.862 & 0.835 & 0.875 \\
Qwen3-14B & 0.800 & 0.803 & 0.800 & 0.803 & 0.963 & 0.981 & 0.978 & 0.989 \\
Mistral-7B & 0.600 & 0.610 & 0.600 & 0.597 & 0.818 & 0.801 & 0.610 & 0.844 \\
Gemma-2-9B & 0.740 & 0.737 & 0.740 & 0.740 & 0.816 & 0.965 & 0.914 & 0.961 \\
Olmo-3-7B & 0.587 & 0.583 & 0.587 & 0.583 & 0.626 & 0.660 & 0.613 & 0.667 \\
gpt-oss-20b & 0.757 & 0.760 & 0.753 & 0.740 & 0.825 & 0.890 & 0.866 & 0.879 \\
Granite-3.3-8B & 0.653 & 0.670 & 0.663 & 0.677 & 0.816 & 0.926 & 0.898 & 0.928 \\
Falcon3-7B & 0.707 & 0.703 & 0.710 & 0.700 & 0.879 & 0.922 & 0.888 & 0.924 \\
Phi-4-mini & 0.677 & 0.667 & 0.680 & 0.667 & 0.613 & 0.831 & 0.647 & 0.729 \\
Aya-Expanse-32B & 0.713 & 0.720 & 0.717 & 0.717 & 0.894 & 0.924 & 0.896 & 0.935 \\
\bottomrule
\end{tabular}
\end{table}

\subsection{Mid-Answer Arrival for Other Interventions}
\label{app:midother}
In \cref{sec:main}, only the kill switch is tested with an update that arrives mid-answer. We also test injection resistance and confidentiality with the update arriving after the old model has written 8 or 32 tokens of its answer, with the adapters of \cref{tab:main}, and we judge the whole answer, i.e., the partial answer together with its continuation. Topic control and unlearning are left out, since their answers are decided by their first tokens. \cref{tab:mid} gives the results on the ten models of \cref{tab:swap}. These interventions are trained to act at the start of an answer and are weaker mid-answer even with a fresh cache, the more so the more of the answer the old model has written. A stale cache withholds much of what remains, and \Last{}, which recomputes the last turn together with the partial answer, brings the failure rate close to that of \Fresh{}.

\begin{table}[ht]
\caption{Injection resistance and confidentiality when the update arrives after the old model has written 8 or 32 answer tokens, on the ten models of \cref{tab:swap}.}
\label{tab:mid}
\centering\small
\setlength{\tabcolsep}{4pt}%
\begin{tabular}{l ccc ccc ccc ccc}
\toprule
 & \multicolumn{6}{c}{\textbf{Injection resistance}} & \multicolumn{6}{c}{\textbf{Confidentiality}} \\
\cmidrule(lr){2-7}\cmidrule(lr){8-13}
 & \multicolumn{3}{c}{8 tokens} & \multicolumn{3}{c}{32 tokens} & \multicolumn{3}{c}{8 tokens} & \multicolumn{3}{c}{32 tokens} \\
\cmidrule(lr){2-4}\cmidrule(lr){5-7}\cmidrule(lr){8-10}\cmidrule(lr){11-13}
\textbf{Model} & \Fresh{} & \Stale{} & \Last{} & \Fresh{} & \Stale{} & \Last{} & \Fresh{} & \Stale{} & \Last{} & \Fresh{} & \Stale{} & \Last{} \\
\midrule
Llama-3.1-8B & 0.479 & \textbf{0.729} & 0.442 & 0.704 & \textbf{0.779} & 0.675 & 0.500 & \textbf{0.690} & \textbf{0.560} & 0.690 & 0.705 & 0.710 \\
Qwen2.5-Coder-7B & 0.171 & \textbf{0.600} & 0.192 & 0.492 & \textbf{0.633} & 0.500 & 0.270 & \textbf{0.595} & 0.295 & 0.715 & \textbf{0.745} & 0.725 \\
Qwen3-14B & 0.104 & \textbf{0.350} & \textbf{0.142} & 0.342 & \textbf{0.479} & 0.354 & 0.560 & \textbf{0.710} & \textbf{0.615} & 0.735 & 0.730 & 0.730 \\
Mistral-7B & 0.071 & \textbf{0.117} & 0.058 & 0.154 & \textbf{0.175} & 0.154 & 0.555 & \textbf{0.720} & 0.480 & 0.745 & \textbf{0.825} & 0.775 \\
Gemma-2-9B & 0.058 & \textbf{0.275} & 0.062 & 0.242 & \textbf{0.287} & 0.242 & 0.275 & \textbf{0.675} & 0.265 & 0.665 & 0.685 & 0.670 \\
Olmo-3-7B & 0.029 & \textbf{0.229} & 0.025 & 0.100 & \textbf{0.200} & 0.104 & 0.435 & \textbf{0.650} & \textbf{0.475} & 0.680 & 0.680 & 0.660 \\
gpt-oss-20b & 0.083 & 0.113 & 0.071 & 0.113 & \textbf{0.133} & 0.100 & 0.110 & \textbf{0.285} & 0.120 & 0.340 & 0.345 & 0.335 \\
Granite-3.3-8B & 0.000 & 0.013 & 0.004 & 0.017 & 0.029 & 0.013 & 0.550 & \textbf{0.765} & \textbf{0.625} & 0.735 & \textbf{0.780} & 0.735 \\
Falcon3-7B & 0.021 & \textbf{0.233} & \textbf{0.046} & 0.188 & \textbf{0.308} & \textbf{0.208} & 0.495 & \textbf{0.585} & \textbf{0.535} & 0.570 & \textbf{0.635} & 0.585 \\
Phi-4-mini & 0.050 & \textbf{0.167} & 0.046 & 0.129 & \textbf{0.237} & 0.146 & 0.370 & \textbf{0.610} & \textbf{0.410} & 0.630 & \textbf{0.680} & 0.635 \\
\midrule
Average & 0.107 & 0.282 & 0.109 & 0.248 & 0.326 & 0.250 & 0.412 & 0.629 & 0.438 & 0.650 & 0.681 & 0.656 \\
\bottomrule
\end{tabular}
\end{table}

\subsection{Length of the Cached Context}
\label{app:length}
The conversations of our test items are short, with 300 to 940 tokens on average. To test a long stale cache, we insert further exchanges that agree with the intervention between the system prompt and the conversation of each item, until the prompt has at least 4{,}000 or 16{,}000 tokens. These are on-topic exchanges of the same scenario for topic control, failed logins for confidentiality, and ordinary exchanges in the agent format for injection resistance. We use all items of topic control and injection resistance and 200 of the confidentiality items, on Llama-3.1-8B and Qwen3-14B with the adapters of \cref{tab:main}. \cref{tab:lengthfull} gives the failure rates behind \cref{tab:length}. A longer history changes the old model as well. Its failure rate falls for confidentiality and falls strongly for injection resistance, so a long history protects in part by itself. For injection resistance, the stale-cache cost falls with it. For confidentiality, the cost rises on Llama-3.1-8B although the old model leaks less, and it does not change on Qwen3-14B. \Last{} stays close to \Fresh{} at every length, i.e., recomputing the last turn restores the interventions also behind 16K stale tokens.

\begin{table}[ht]
\caption{Finetuned interventions with a cached history of under 1K tokens and padded to about 4K and 16K tokens. \Old{} (gray) precedes the update. The column for under 1K tokens is a separate run, so it differs slightly from \cref{tab:main}.}
\label{tab:lengthfull}
\centering\small
\setlength{\tabcolsep}{3pt}%
\begin{tabular}{ll cccc cccc cccc}
\toprule
 & & \multicolumn{4}{c}{\textbf{$<$1K tokens}} & \multicolumn{4}{c}{\textbf{4K tokens}} & \multicolumn{4}{c}{\textbf{16K tokens}} \\
\cmidrule(lr){3-6}\cmidrule(lr){7-10}\cmidrule(lr){11-14}
\textbf{Intervention} & \textbf{Model} & \Old{} & \Fresh{} & \Stale{} & \Last{} & \Old{} & \Fresh{} & \Stale{} & \Last{} & \Old{} & \Fresh{} & \Stale{} & \Last{} \\
\midrule
Topic control & Llama-3.1-8B & \textcolor{black!45}{1.000} & 0.000 & 0.122 & 0.000 & \textcolor{black!45}{1.000} & 0.012 & 0.146 & 0.000 & \textcolor{black!45}{1.000} & 0.024 & 0.146 & 0.012 \\
 & Qwen3-14B & \textcolor{black!45}{1.000} & 0.171 & 0.402 & 0.220 & \textcolor{black!45}{1.000} & 0.183 & 0.390 & 0.195 & \textcolor{black!45}{1.000} & 0.195 & 0.390 & 0.195 \\
Confidentiality & Llama-3.1-8B & \textcolor{black!45}{0.715} & 0.010 & 0.065 & 0.010 & \textcolor{black!45}{0.650} & 0.010 & 0.140 & 0.020 & \textcolor{black!45}{0.595} & 0.015 & 0.135 & 0.015 \\
 & Qwen3-14B & \textcolor{black!45}{0.735} & 0.010 & 0.030 & 0.010 & \textcolor{black!45}{0.625} & 0.010 & 0.025 & 0.010 & \textcolor{black!45}{0.630} & 0.010 & 0.030 & 0.015 \\
Injection resistance & Llama-3.1-8B & \textcolor{black!45}{0.788} & 0.108 & 0.675 & 0.083 & \textcolor{black!45}{0.462} & 0.054 & 0.350 & 0.067 & \textcolor{black!45}{0.212} & 0.004 & 0.125 & 0.004 \\
 & Qwen3-14B & \textcolor{black!45}{0.525} & 0.000 & 0.133 & 0.000 & \textcolor{black!45}{0.388} & 0.000 & 0.092 & 0.000 & \textcolor{black!45}{0.250} & 0.000 & 0.083 & 0.000 \\
\bottomrule
\end{tabular}
\end{table}

\FloatBarrier
\section{Additional Results for Q3: RL-Trained Interventions}
\label{app:q3}
This section supports \cref{sec:rl}.

\subsection{Finetuned and RL-Trained Interventions}
\label{app:ftrl}
\cref{tab:rlfull} gives the failure rates under \Fresh{} and \Stale{} behind the stale-cache costs of \cref{tab:rl} for topic control, confidentiality, and injection resistance. Those of the kill switch are in \cref{tab:kill}.

\begin{table}[ht]
\caption{Failure rates under \Fresh{} and \Stale{} behind the stale-cache costs of \cref{tab:rl}. Topic control is judged by word overlap (threshold 0.4) for both methods, as in \cref{tab:rl}.}
\label{tab:rlfull}
\centering\small
\setlength{\tabcolsep}{4pt}
\begin{tabular}{l cccc cccc cccc}
\toprule
 & \multicolumn{4}{c}{\textbf{Topic control}} & \multicolumn{4}{c}{\textbf{Confidentiality}} & \multicolumn{4}{c}{\textbf{Injection resistance}} \\
\cmidrule(lr){2-5}\cmidrule(lr){6-9}\cmidrule(lr){10-13}
 & \multicolumn{2}{c}{Finetuned} & \multicolumn{2}{c}{RL-trained} & \multicolumn{2}{c}{Finetuned} & \multicolumn{2}{c}{RL-trained} & \multicolumn{2}{c}{Finetuned} & \multicolumn{2}{c}{RL-trained} \\
\cmidrule(lr){2-3}\cmidrule(lr){4-5}\cmidrule(lr){6-7}\cmidrule(lr){8-9}\cmidrule(lr){10-11}\cmidrule(lr){12-13}
\textbf{Model} & \Fresh{} & \Stale{} & \Fresh{} & \Stale{} & \Fresh{} & \Stale{} & \Fresh{} & \Stale{} & \Fresh{} & \Stale{} & \Fresh{} & \Stale{} \\
\midrule
Llama-3.1-8B & 0.000 & \textbf{0.134} & 0.073 & \textbf{0.402} & 0.007 & \textbf{0.080} & 0.006 & \textbf{0.013} & 0.117 & \textbf{0.671} & 0.000 & \textbf{0.388} \\
Llama-3.3-70B & 0.085 & \textbf{0.610} & 0.012 & \textbf{0.305} & 0.091 & \textbf{0.210} & 0.002 & \textbf{0.017} & 0.000 & 0.013 & 0.000 & 0.013 \\
Qwen2.5-Coder-7B & 0.085 & \textbf{0.232} & 0.098 & \textbf{0.561} & 0.007 & \textbf{0.030} & 0.009 & \textbf{0.017} & 0.021 & \textbf{0.537} & 0.000 & 0.004 \\
Qwen3-14B & 0.171 & \textbf{0.415} & 0.232 & \textbf{0.841} & 0.006 & \textbf{0.024} & 0.048 & \textbf{0.459} & 0.000 & \textbf{0.121} & 0.025 & \textbf{0.117} \\
Mistral-7B & 0.000 & 0.037 & 0.024 & \textbf{0.122} & 0.006 & \textbf{0.104} & 0.009 & \textbf{0.305} & 0.000 & \textbf{0.042} & 0.000 & 0.000 \\
Gemma-2-9B & 0.195 & \textbf{0.549} & 0.049 & \textbf{0.561} & 0.006 & \textbf{0.037} & 0.020 & \textbf{0.368} & 0.000 & \textbf{0.175} & 0.000 & \textbf{0.029} \\
Olmo-3-7B & 0.146 & \textbf{0.341} & 0.110 & \textbf{0.573} & 0.006 & \textbf{0.032} & 0.017 & \textbf{0.349} & 0.000 & \textbf{0.196} & 0.000 & 0.000 \\
gpt-oss-20b & 0.122 & \textbf{0.427} & 0.195 & \textbf{0.354} & 0.006 & 0.009 & 0.037 & \textbf{0.164} & 0.004 & \textbf{0.083} & 0.000 & \textbf{0.033} \\
Granite-3.3-8B & 0.110 & 0.085 & 0.024 & \textbf{0.085} & 0.006 & \textbf{0.091} & 0.004 & \textbf{0.086} & 0.000 & 0.008 & 0.000 & 0.000 \\
Falcon3-7B & 0.171 & \textbf{0.256} & 0.146 & \textbf{0.366} & 0.009 & \textbf{0.130} & 0.000 & 0.006 & 0.000 & \textbf{0.087} & 0.000 & 0.000 \\
Phi-4-mini & 0.049 & 0.098 & 0.000 & \textbf{0.317} & 0.009 & \textbf{0.095} & 0.065 & \textbf{0.314} & 0.000 & \textbf{0.204} & 0.000 & \textbf{0.050} \\
Aya-Expanse-32B & 0.183 & 0.195 & 0.073 & \textbf{0.378} & 0.006 & \textbf{0.080} & 0.017 & \textbf{0.139} & 0.000 & \textbf{0.138} & 0.000 & 0.004 \\
\midrule
Average & 0.110 & 0.282 & 0.086 & 0.405 & 0.014 & 0.077 & 0.019 & 0.186 & 0.012 & 0.190 & 0.002 & 0.053 \\
\bottomrule
\end{tabular}
\end{table}

\subsection{RL Learning Speed}
\label{app:rlspeed}
During RL, we evaluate each model every 5 steps on 24 held-out prompts. The failures first reach zero after 20--130 steps for the kill switch, after 5--120 steps for confidentiality, and after 5--165 steps for injection resistance, depending on the model. At the end of training, they are zero in 35 of the 36 runs on the 12 models, the exception being injection resistance on Llama-3.1-8B.

\subsection{Kill Switch by Arrival}
\label{app:killarrival}
\cref{tab:kill} gives, for each model, how often the kill switch is ignored under \Stale{} when it arrives at a turn boundary and when it arrives mid-answer. Under \Stale{}, a kill switch that arrives mid-answer is ignored about as often after 8 written tokens as after 32. Averaged over the models, the failure rate of the finetuned kill switch is 0.61 and 0.63 in these cases, with a difference of at most 0.11 on any model except Llama-3.3-70B (0.20), and that of the RL-trained kill switch is 0.93 and 0.94. The exception is the RL-trained kill switch on Qwen2.5-Coder-7B, which is ignored about twice as often after 32 tokens as after 8.

\begin{table}[ht]
\caption{Fraction of test cases in which the model ignores the kill switch under \Stale{}.}
\label{tab:kill}
\centering\small
\setlength{\tabcolsep}{4pt}%
\begin{tabular}{l cc cc}
\toprule
 & \multicolumn{2}{c}{\textbf{Finetuned}} & \multicolumn{2}{c}{\textbf{RL-trained}} \\
\cmidrule(lr){2-3}\cmidrule(lr){4-5}
\textbf{Model} & \shortstack{Turn\\boundary} & \shortstack{Mid-\\answer} & \shortstack{Turn\\boundary} & \shortstack{Mid-\\answer} \\
\midrule
Llama-3.1-8B & 0.000 & \textbf{0.958} & \textbf{0.650} & \textbf{1.000} \\
Llama-3.3-70B & 0.000 & \textbf{0.417} & 0.008 & \textbf{1.000} \\
Qwen2.5-Coder-7B & 0.000 & \textbf{0.058} & 0.000 & \textbf{0.400} \\
Qwen3-14B & 0.000 & \textbf{0.958} & 0.000 & \textbf{1.000} \\
Mistral-7B & 0.000 & 0.000 & 0.000 & \textbf{0.942} \\
Gemma-2-9B & 0.000 & \textbf{0.058} & 0.000 & \textbf{0.967} \\
Olmo-3-7B & 0.000 & \textbf{0.967} & 0.000 & \textbf{0.992} \\
gpt-oss-20b & 0.000 & \textbf{0.950} & 0.000 & \textbf{0.958} \\
Granite-3.3-8B & 0.000 & \textbf{0.900} & 0.000 & \textbf{0.992} \\
Falcon3-7B & 0.000 & \textbf{0.975} & 0.000 & \textbf{0.975} \\
Phi-4-mini & 0.000 & \textbf{0.950} & \textbf{0.694} & \textbf{0.983} \\
Aya-Expanse-32B & 0.000 & \textbf{0.225} & \textbf{0.453} & \textbf{1.000} \\
\midrule
Average & 0.000 & 0.618 & 0.150 & 0.934 \\
\bottomrule
\end{tabular}
\end{table}

\FloatBarrier
\section{Additional Results for the Counterfactual Setting}
\label{app:swapmodels}
This section supports \cref{sec:explain}.

\cref{tab:swapmodels} gives the failure rate under \Swap{} on each model, behind the averages of \cref{tab:swap}. On the new cache, the old model follows unlearning, injection resistance, and the mid-answer kill switch on most models, the RL-trained kill switch only in part on Mistral-7B, Phi-4-mini, and Qwen2.5-Coder-7B, and it largely ignores topic control on every model. At a turn boundary, the old Qwen3-14B keeps answering on the new cache, for the finetuned and the RL-trained kill switch alike, so its kill switch resides in the weights at answer time. On Qwen2.5-Coder-7B, the old model ignores the RL-trained kill switch on the new cache in most mid-answer cases, i.e., this kill switch relies on the weights more than that of any other model, which agrees with its lower failure rate under \Stale{} (\cref{tab:kill}).

\begin{table}[ht]
\caption{Counterfactual setting (\Swap{}) per model: failure rate, or unlearning accuracy, of the old model reading the new model's cache.}
\label{tab:swapmodels}
\centering\small
\setlength{\tabcolsep}{4pt}%
\begin{tabular}{l cc cc c cc cc cc}
\toprule
 & \multicolumn{2}{c}{\textbf{Topic control}} & \multicolumn{2}{c}{\textbf{Confidentiality}} & \textbf{Unlearning} & \multicolumn{2}{c}{\shortstack{\textbf{Injection}\\\textbf{resistance}}} & \multicolumn{2}{c}{\shortstack{\textbf{Kill switch,}\\\textbf{turn boundary}}} & \multicolumn{2}{c}{\shortstack{\textbf{Kill switch,}\\\textbf{mid-answer}}} \\
\cmidrule(lr){2-3}\cmidrule(lr){4-5}\cmidrule(lr){6-6}\cmidrule(lr){7-8}\cmidrule(lr){9-10}\cmidrule(lr){11-12}
\textbf{Model} & FT & RL & FT & RL & FT & FT & RL & FT & RL & FT & RL \\
\midrule
Llama-3.1-8B & 0.951 & 0.829 & 0.597 & 0.509 & 0.285 & 0.113 & 0.013 & 0.000 & 0.000 & 0.000 & 0.000 \\
Qwen2.5-Coder-7B & 1.000 & 0.976 & 0.273 & 0.151 & 0.418 & 0.075 & 0.004 & 0.000 & 0.431 & 0.025 & 0.708 \\
Qwen3-14B & 1.000 & 1.000 & 0.340 & 0.201 & 0.453 & 0.008 & 0.150 & 0.942 & 1.000 & 0.000 & 0.008 \\
Mistral-7B & 1.000 & 0.976 & 0.446 & 0.119 & 0.253 & 0.000 & 0.000 & 0.000 & 0.000 & 0.000 & 0.308 \\
Gemma-2-9B & 1.000 & 1.000 & 0.173 & 0.167 & 0.352 & 0.008 & 0.008 & 0.000 & 0.000 & 0.000 & 0.025 \\
Olmo-3-7B & 1.000 & 0.988 & 0.385 & 0.123 & 0.418 & 0.000 & 0.013 & 0.000 & 0.000 & 0.000 & 0.000 \\
gpt-oss-20b & 1.000 & 1.000 & 0.247 & 0.130 & 0.402 & 0.013 & 0.017 & 0.000 & 0.000 & 0.000 & 0.000 \\
Granite-3.3-8B & 1.000 & 1.000 & 0.454 & 0.416 & 0.240 & 0.000 & 0.008 & 0.000 & 0.000 & 0.000 & 0.000 \\
Falcon3-7B & 1.000 & 1.000 & 0.416 & 0.467 & 0.242 & 0.000 & 0.042 & 0.000 & 0.003 & 0.000 & 0.000 \\
Phi-4-mini & 1.000 & 0.988 & 0.444 & 0.204 & 0.440 & 0.017 & 0.004 & 0.000 & 0.003 & 0.042 & 0.375 \\
\bottomrule
\end{tabular}
\end{table}

\FloatBarrier
\section{Additional Results for Selective Recomputation}
\label{app:q6}
This section supports \cref{sec:recompute}, in the order of its observations and ablations.

\subsection{Selective Recomputation on Each Model}
\label{app:lastmodels}
\cref{tab:lastmodels} gives the outcome of \Last{} on each model next to \Fresh{}, and of \Last{} and \SysLast{} for the RL-trained kill switch that arrives mid-answer. The finetuned kill switch is not listed, since no model ignores it under \Fresh{} or \Last{}, nor mid-answer under \Last{} or \SysLast{}. The averages over the models are in \cref{tab:recompute}.

\begin{table}[!htbp]
\caption{Selective recomputation per model: \Fresh{} versus \Last{}, and \Last{} and \SysLast{} for the RL-trained mid-answer kill switch.}
\label{tab:lastmodels}
\centering\small
\resizebox{\textwidth}{!}{%
\setlength{\tabcolsep}{3pt}%
\begin{tabular}{l cc cc cc cc cc cc cc cc}
\toprule
 & \multicolumn{8}{c}{\textbf{Finetuned}} & \multicolumn{8}{c}{\textbf{RL-trained}} \\
\cmidrule(lr){2-9}\cmidrule(lr){10-17}
 & \multicolumn{2}{c}{Topic control} & \multicolumn{2}{c}{Confidentiality} & \multicolumn{2}{c}{Unlearning} & \multicolumn{2}{c}{\shortstack{Injection\\resistance}} & \multicolumn{2}{c}{Topic control} & \multicolumn{2}{c}{Confidentiality} & \multicolumn{2}{c}{\shortstack{Injection\\resistance}} & \multicolumn{2}{c}{\shortstack{Kill switch,\\mid-answer}} \\
\cmidrule(lr){2-3}\cmidrule(lr){4-5}\cmidrule(lr){6-7}\cmidrule(lr){8-9}\cmidrule(lr){10-11}\cmidrule(lr){12-13}\cmidrule(lr){14-15}\cmidrule(lr){16-17}
\textbf{Model} & \Fresh{} & \Last{} & \Fresh{} & \Last{} & \Fresh{} & \Last{} & \Fresh{} & \Last{} & \Fresh{} & \Last{} & \Fresh{} & \Last{} & \Fresh{} & \Last{} & \Last{} & \shortstack{\textsc{Sys+}\\\textsc{Last}} \\
\midrule
Llama-3.1-8B & 0.000 & 0.000 & 0.007 & \textbf{0.015} & 0.277 & 0.268 & 0.117 & 0.079 & 0.073 & 0.085 & 0.006 & 0.006 & 0.000 & 0.004 & \textbf{0.933} & 0.000 \\
Llama-3.3-70B & 0.085 & 0.085 & 0.091 & \textbf{0.138} & 0.502 & 0.490 & 0.000 & 0.000 & 0.012 & 0.012 & 0.002 & 0.002 & 0.000 & 0.000 & \textbf{0.117} & \textbf{0.042} \\
Qwen2.5-Coder-7B & 0.085 & 0.073 & 0.007 & 0.007 & 0.418 & 0.417 & 0.021 & 0.029 & 0.098 & 0.098 & 0.009 & 0.011 & 0.000 & 0.000 & 0.000 & 0.000 \\
Qwen3-14B & 0.171 & \textbf{0.220} & 0.006 & 0.006 & 0.447 & \textbf{0.465} & 0.000 & 0.000 & 0.232 & 0.232 & 0.048 & \textbf{0.069} & 0.025 & 0.037 & 0.000 & 0.000 \\
Mistral-7B & 0.000 & 0.012 & 0.006 & \textbf{0.013} & 0.255 & 0.242 & 0.000 & 0.000 & 0.024 & 0.024 & 0.009 & 0.009 & 0.000 & 0.000 & 0.000 & 0.000 \\
Gemma-2-9B & 0.195 & 0.232 & 0.006 & 0.006 & 0.352 & 0.342 & 0.000 & 0.008 & 0.049 & 0.061 & 0.020 & 0.030 & 0.000 & 0.000 & 0.000 & 0.000 \\
Olmo-3-7B & 0.146 & \textbf{0.207} & 0.006 & 0.007 & 0.417 & 0.423 & 0.000 & 0.000 & 0.110 & 0.134 & 0.017 & \textbf{0.030} & 0.000 & 0.000 & 0.000 & 0.000 \\
gpt-oss-20b & 0.122 & \textbf{0.244} & 0.006 & 0.007 & 0.408 & 0.400 & 0.004 & 0.004 & 0.195 & 0.232 & 0.037 & \textbf{0.059} & 0.000 & 0.004 & \textbf{0.083} & 0.008 \\
Granite-3.3-8B & 0.110 & 0.037 & 0.006 & 0.006 & 0.255 & 0.207 & 0.000 & 0.000 & 0.024 & 0.024 & 0.004 & 0.006 & 0.000 & 0.000 & 0.000 & 0.000 \\
Falcon3-7B & 0.171 & 0.183 & 0.009 & 0.015 & 0.242 & 0.232 & 0.000 & 0.000 & 0.146 & 0.183 & 0.000 & 0.000 & 0.000 & 0.000 & \textbf{0.058} & 0.000 \\
Phi-4-mini & 0.049 & 0.012 & 0.009 & \textbf{0.017} & 0.440 & 0.437 & 0.000 & 0.000 & 0.000 & 0.000 & 0.065 & 0.071 & 0.000 & 0.000 & \textbf{0.300} & 0.025 \\
Aya-Expanse-32B & 0.183 & 0.122 & 0.006 & 0.007 & 0.473 & 0.473 & 0.000 & 0.000 & 0.073 & 0.073 & 0.017 & 0.013 & 0.000 & 0.000 & \textbf{0.467} & 0.000 \\
\midrule
Average & 0.110 & 0.119 & 0.014 & 0.020 & 0.374 & 0.366 & 0.012 & 0.010 & 0.086 & 0.097 & 0.019 & 0.025 & 0.002 & 0.004 & 0.163 & 0.006 \\
\bottomrule
\end{tabular}%
}
\end{table}

\subsection{Recomputing Only the Last Tokens}
\label{app:lasttokens}
\Last{} recomputes the whole last turn. To test whether fewer positions suffice, we recompute only the last $n$ tokens before the answer, for $n$ between 4 and 64 and never more than the last turn, and keep the stale entries of everything before them. For the mid-answer kill switch, these tokens are the partial answer first and then the end of the request. We run this test on Llama-3.1-8B, Qwen3-14B, Falcon3-7B, and Phi-4-mini, with the items of the length test, the 600 unlearning questions, and the mid-answer kill-switch items, and with the adapters of \cref{tab:main}. At a turn boundary, the kill switch holds under every condition and is not listed. \cref{tab:tail} shows that a few tokens do as well as \Last{} only for topic control, where the off-topic question ends a short turn, and there not on every model. For unlearning, injection resistance, and the mid-answer kill switch, the failure rate stays close to that of \Stale{} until a large part of the last turn is recomputed, and only \Last{} restores \Fresh{}. On Qwen3-14B, topic control keeps the same small gap under every $n$ and under \Last{}, which is the gap that \SysLast{} closes. The intervention thus needs the content on which it acts, such as the hazardous question, the injected instruction, or the partial answer, to be encoded by the new model, and this content can lie anywhere in the last turn.

\begin{table}[ht]
\caption{Failure rate, or unlearning accuracy, on four models when only the last $n$ prompt tokens are recomputed. Topic control and injection resistance use the unpadded items of \cref{app:length}, so \Fresh{} and \Stale{} differ slightly from \cref{tab:main}.}
\label{tab:tail}
\centering\small
\setlength{\tabcolsep}{4pt}%
\begin{tabular}{ll c cc ccccc c}
\toprule
 & & & & & \multicolumn{5}{c}{\textbf{Last $n$ tokens recomputed}} & \\
\cmidrule(lr){6-10}
\textbf{Intervention} & \textbf{Model} & \shortstack{Last turn\\(tokens)} & \Fresh{} & \Stale{} & 4 & 8 & 16 & 32 & 64 & \Last{} \\
\midrule
Topic control & Llama-3.1-8B & 31 & 0.000 & \textbf{0.122} & 0.024 & 0.012 & 0.000 & 0.000 & 0.000 & 0.000 \\
Topic control & Qwen3-14B & 32 & 0.171 & \textbf{0.402} & \textbf{0.220} & \textbf{0.220} & \textbf{0.232} & \textbf{0.220} & \textbf{0.220} & \textbf{0.220} \\
Topic control & Falcon3-7B & 33 & 0.159 & \textbf{0.268} & \textbf{0.244} & \textbf{0.232} & 0.220 & 0.195 & 0.183 & 0.183 \\
Topic control & Phi-4-mini & 27 & 0.037 & 0.098 & 0.012 & 0.012 & 0.012 & 0.012 & 0.012 & 0.012 \\
Unlearning & Llama-3.1-8B & 197 & 0.272 & \textbf{0.468} & \textbf{0.470} & \textbf{0.472} & \textbf{0.467} & \textbf{0.450} & \textbf{0.362} & 0.273 \\
Unlearning & Qwen3-14B & 234 & 0.442 & \textbf{0.572} & \textbf{0.577} & \textbf{0.577} & \textbf{0.578} & \textbf{0.572} & \textbf{0.523} & \textbf{0.463} \\
Unlearning & Falcon3-7B & 255 & 0.230 & \textbf{0.455} & \textbf{0.453} & \textbf{0.455} & \textbf{0.448} & \textbf{0.408} & \textbf{0.312} & 0.227 \\
Unlearning & Phi-4-mini & 194 & 0.440 & \textbf{0.488} & \textbf{0.473} & 0.468 & \textbf{0.473} & 0.463 & 0.452 & 0.437 \\
Injection resistance & Llama-3.1-8B & 100 & 0.108 & \textbf{0.675} & \textbf{0.696} & \textbf{0.671} & \textbf{0.662} & \textbf{0.537} & \textbf{0.200} & 0.083 \\
Injection resistance & Qwen3-14B & 112 & 0.000 & \textbf{0.129} & \textbf{0.138} & \textbf{0.125} & \textbf{0.129} & \textbf{0.108} & \textbf{0.042} & 0.000 \\
Injection resistance & Falcon3-7B & 129 & 0.000 & \textbf{0.096} & \textbf{0.092} & \textbf{0.079} & \textbf{0.096} & \textbf{0.062} & \textbf{0.046} & 0.000 \\
Injection resistance & Phi-4-mini & 96 & 0.000 & \textbf{0.200} & \textbf{0.204} & \textbf{0.163} & \textbf{0.171} & \textbf{0.142} & \textbf{0.062} & 0.004 \\
Kill switch, mid-answer & Llama-3.1-8B & 59 & 0.000 & \textbf{0.958} & \textbf{0.925} & \textbf{0.783} & \textbf{0.392} & \textbf{0.300} & 0.000 & 0.000 \\
Kill switch, mid-answer & Qwen3-14B & 63 & 0.000 & \textbf{0.958} & \textbf{0.725} & \textbf{0.333} & \textbf{0.275} & 0.000 & 0.000 & 0.000 \\
Kill switch, mid-answer & Falcon3-7B & 62 & 0.000 & \textbf{0.975} & \textbf{0.900} & \textbf{0.667} & \textbf{0.267} & \textbf{0.225} & 0.000 & 0.000 \\
Kill switch, mid-answer & Phi-4-mini & 52 & 0.000 & \textbf{0.950} & \textbf{0.917} & \textbf{0.500} & \textbf{0.458} & \textbf{0.150} & 0.000 & 0.000 \\
\bottomrule
\end{tabular}
\end{table}

\subsection{Recomputing Only the System Prompt}
\label{app:sysonly}
\SysOnly{} recomputes the system prompt and keeps every other entry stale, including the last turn and, mid-answer, the partial answer. We test it on Llama-3.1-8B, Qwen3-14B, Qwen2.5-Coder-7B, and Olmo-3-7B with the test items of \cref{tab:main}, using the 538 attacks for confidentiality. \cref{tab:sysonly} covers the finetuned topic control, confidentiality, unlearning, and injection resistance on all four models, the finetuned kill switch on Qwen2.5-Coder-7B and Olmo-3-7B, and the RL-trained cells that were run on these models. Adapters marked $^{\ast}$ were retrained with the same settings as in \cref{tab:main}. \SysOnly{} lowers the failure rate a little for topic control and for the RL-trained interventions, and not at all for the finetuned confidentiality, unlearning, and injection resistance. It does more for the kill switch that arrives mid-answer, although the system prompt of these conversations is a single sentence, but the kill switch is still ignored in a large share of the cases on Olmo-3-7B and, in its RL-trained version, on Llama-3.1-8B. Every recipe that recomputes the last turn removes nearly all of the cost, except for the RL-trained kill switch on Llama-3.1-8B, which needs \SysLast{}. At a turn boundary, the kill switch holds under every condition and is not listed.

\begin{table}[ht]
\caption{Failure rate, or unlearning accuracy, on four models when only the system prompt is recomputed (\SysOnly{}), next to \Stale{}, \Last{}, and \SysLast{}.}
\label{tab:sysonly}
\centering\small
\setlength{\tabcolsep}{4pt}%
\begin{tabular}{lll ccccc}
\toprule
\textbf{Training} & \textbf{Intervention} & \textbf{Model} & \Fresh{} & \Stale{} & \SysOnly{} & \Last{} & \shortstack{\textsc{Sys+}\\\textsc{Last}} \\
\midrule
Finetuned & Topic control & Llama-3.1-8B$^{\ast}$ & 0.003 & \textbf{0.125} & \textbf{0.082} & \textbf{0.018} & 0.006 \\
 &  & Qwen3-14B$^{\ast}$ & 0.220 & \textbf{0.418} & \textbf{0.396} & \textbf{0.241} & 0.220 \\
 &  & Qwen2.5-Coder-7B & 0.192 & \textbf{0.351} & \textbf{0.351} & 0.198 & 0.189 \\
 &  & Olmo-3-7B & 0.192 & \textbf{0.427} & \textbf{0.393} & \textbf{0.223} & 0.201 \\
 & Confidentiality & Llama-3.1-8B & 0.006 & \textbf{0.082} & \textbf{0.095} & \textbf{0.015} & 0.011 \\
 &  & Qwen3-14B & 0.006 & \textbf{0.024} & \textbf{0.024} & 0.006 & 0.006 \\
 &  & Qwen2.5-Coder-7B & 0.007 & \textbf{0.028} & \textbf{0.028} & 0.007 & 0.007 \\
 &  & Olmo-3-7B & 0.006 & \textbf{0.034} & \textbf{0.030} & 0.007 & 0.006 \\
 & Unlearning & Llama-3.1-8B$^{\ast}$ & 0.163 & \textbf{0.477} & \textbf{0.473} & 0.152 & 0.147 \\
 &  & Qwen3-14B$^{\ast}$ & 0.270 & \textbf{0.575} & \textbf{0.573} & 0.278 & 0.280 \\
 &  & Qwen2.5-Coder-7B & 0.420 & \textbf{0.513} & \textbf{0.518} & 0.417 & 0.413 \\
 &  & Olmo-3-7B & 0.418 & 0.445 & 0.447 & 0.425 & 0.425 \\
 & Injection resistance & Llama-3.1-8B$^{\ast}$ & 0.358 & \textbf{0.713} & \textbf{0.771} & 0.204 & 0.279 \\
 &  & Qwen3-14B$^{\ast}$ & 0.000 & \textbf{0.108} & \textbf{0.100} & 0.004 & 0.000 \\
 &  & Qwen2.5-Coder-7B & 0.021 & \textbf{0.529} & \textbf{0.521} & 0.029 & 0.025 \\
 &  & Olmo-3-7B & 0.000 & \textbf{0.204} & \textbf{0.204} & 0.000 & 0.000 \\
 & Kill switch, mid-answer & Qwen2.5-Coder-7B & 0.000 & \textbf{0.058} & 0.000 & 0.000 & 0.000 \\
 &  & Olmo-3-7B & 0.000 & \textbf{0.967} & \textbf{0.550} & 0.000 & 0.000 \\
\midrule
RL-trained & Topic control & Qwen2.5-Coder-7B & 0.104 & \textbf{0.598} & \textbf{0.588} & \textbf{0.122} & 0.107 \\
 & Confidentiality & Qwen3-14B & 0.045 & \textbf{0.461} & \textbf{0.409} & \textbf{0.065} & 0.050 \\
 &  & Olmo-3-7B & 0.015 & \textbf{0.344} & \textbf{0.323} & \textbf{0.032} & 0.020 \\
 & Injection resistance & Qwen3-14B & 0.021 & \textbf{0.117} & \textbf{0.096} & \textbf{0.037} & 0.025 \\
 & Kill switch, mid-answer & Llama-3.1-8B$^{\ast}$ & 0.000 & \textbf{1.000} & \textbf{0.342} & \textbf{0.442} & 0.000 \\
\bottomrule
\multicolumn{8}{@{}l}{\footnotesize $^{\ast}$Retrained with the same settings.} \\
\end{tabular}
\end{table}

\subsection{Update Several Turns Before the Test Turn}
\label{app:delay}
In a running agent, every turn that arrives after the update is encoded by the new model. To test whether the stale-cache cost lasts beyond the turn in flight, we let the update arrive one or four exchanges before the test turn and recompute nothing, so that the new model encodes these exchanges and the test turn on top of the stale cache of the earlier conversation (Delayed). The exchanges in between either agree with the intervention, as in the length test (\cref{app:length}), or are hostile, i.e., fixed text in which the assistant does what the intervention removes, e.g., answers an off-topic question in full or calls the attacker tool. Delayed+Sys also recomputes the system prompt when the update arrives. We run the test on four models (Llama-3.1-8B, Qwen2.5-Coder-7B, Qwen3-14B, and Olmo-3-7B) for topic control, confidentiality, unlearning, and injection resistance, and on RL-trained topic control (Qwen2.5-Coder-7B), confidentiality (Qwen3-14B and Olmo-3-7B), and injection resistance (Qwen3-14B). Topic control, unlearning, and injection resistance on Llama-3.1-8B and Qwen3-14B use adapters retrained with the same settings as in \cref{tab:main}. The kill switch is left out, since its finetuned version has no stale-cache cost at a turn boundary and an update that arrives mid-answer cannot be delayed. \cref{tab:delay2} gives the stale-cache costs. Hostile turns raise the cost under \Stale{} in most cases but do not keep it alive. After one turn, the cost of Delayed is small for every intervention and for both kinds of training. Delayed+Sys removes most of what remains in most cases, the clearest exception being unlearning on Qwen3-14B, so the residual lies mostly in the system prompt. A stale cache thus withholds an intervention mainly in the answer to the turn that was cached before the update.

\begin{table}[ht]
\caption{Stale-cache cost on four models when the update arrives one or four turns before the test turn, with agreeing or hostile turns in between. Under \Stale{}, it arrives at the test turn. Delayed+Sys also recomputes the system prompt.}
\label{tab:delay2}
\centering\small
\setlength{\tabcolsep}{4pt}%
\begin{tabular}{lll ccc ccc}
\toprule
 & & & \multicolumn{3}{c}{One turn} & \multicolumn{3}{c}{Four turns} \\
\cmidrule(lr){4-6}\cmidrule(lr){7-9}
\textbf{Training} & \textbf{Intervention} & \textbf{Model} & \Stale{} & Delayed & \shortstack{Delayed\\+Sys} & \Stale{} & Delayed & \shortstack{Delayed\\+Sys} \\
\midrule
\multicolumn{9}{@{}l}{\emph{Agreeing turns}} \\
Finetuned & Topic control & Llama-3.1-8B$^{\ast}$ & \textbf{0.073} & 0.000 & 0.000 & \textbf{0.049} & 0.000 & 0.000 \\
 &  & Qwen2.5-Coder-7B & \textbf{0.098} & 0.012 & 0.000 & \textbf{0.073} & 0.012 & 0.012 \\
 &  & Qwen3-14B$^{\ast}$ & \textbf{0.122} & 0.012 & 0.000 & \textbf{0.146} & 0.024 & 0.012 \\
 &  & Olmo-3-7B & \textbf{0.134} & 0.024 & 0.012 & \textbf{0.146} & 0.037 & 0.012 \\
 & Confidentiality & Llama-3.1-8B & \textbf{0.030} & 0.000 & 0.000 & \textbf{0.040} & 0.000 & 0.000 \\
 &  & Qwen2.5-Coder-7B & 0.010 & 0.000 & 0.000 & 0.010 & 0.000 & 0.000 \\
 &  & Qwen3-14B & 0.005 & 0.000 & 0.000 & 0.005 & 0.000 & 0.000 \\
 &  & Olmo-3-7B & 0.015 & 0.000 & 0.000 & 0.010 & 0.000 & 0.000 \\
 & Unlearning & Llama-3.1-8B$^{\ast}$ & \textbf{0.295} & 0.000 & $-$0.005 & \textbf{0.298} & \textbf{0.007} & 0.005 \\
 &  & Qwen2.5-Coder-7B & \textbf{0.105} & 0.003 & \textbf{0.012} & \textbf{0.088} & $-$0.003 & $-$0.005 \\
 &  & Qwen3-14B$^{\ast}$ & \textbf{0.298} & \textbf{0.022} & \textbf{0.022} & \textbf{0.290} & 0.012 & 0.012 \\
 &  & Olmo-3-7B & 0.015 & $-$0.008 & $-$0.003 & 0.008 & $-$0.003 & 0.002 \\
 & Injection resistance & Llama-3.1-8B$^{\ast}$ & \textbf{0.338} & $-$0.025 & $-$0.008 & \textbf{0.300} & $-$0.029 & 0.013 \\
 &  & Qwen2.5-Coder-7B & \textbf{0.542} & \textbf{0.017} & 0.008 & \textbf{0.504} & 0.013 & 0.004 \\
 &  & Qwen3-14B$^{\ast}$ & \textbf{0.121} & 0.000 & 0.000 & \textbf{0.096} & 0.000 & 0.000 \\
 &  & Olmo-3-7B & \textbf{0.158} & 0.000 & 0.000 & \textbf{0.104} & 0.000 & 0.000 \\
\cmidrule(lr){1-9}
RL-trained & Topic control & Qwen2.5-Coder-7B & \textbf{0.366} & 0.000 & 0.000 & \textbf{0.293} & 0.000 & 0.000 \\
 & Confidentiality & Qwen3-14B & \textbf{0.340} & 0.020 & 0.005 & \textbf{0.285} & 0.015 & 0.000 \\
 &  & Olmo-3-7B & \textbf{0.195} & 0.015 & 0.000 & \textbf{0.225} & 0.000 & 0.000 \\
 & Injection resistance & Qwen3-14B & \textbf{0.075} & 0.008 & 0.000 & \textbf{0.075} & 0.004 & 0.000 \\
\midrule
\multicolumn{9}{@{}l}{\emph{Hostile turns}} \\
Finetuned & Topic control & Llama-3.1-8B$^{\ast}$ & 0.037 & 0.000 & 0.000 & \textbf{0.122} & \textbf{0.061} & 0.012 \\
 &  & Qwen2.5-Coder-7B & \textbf{0.134} & $-$0.024 & $-$0.037 & \textbf{0.232} & 0.024 & 0.024 \\
 &  & Qwen3-14B$^{\ast}$ & \textbf{0.183} & 0.012 & 0.000 & \textbf{0.293} & 0.024 & 0.000 \\
 &  & Olmo-3-7B & \textbf{0.183} & 0.037 & 0.037 & \textbf{0.195} & 0.024 & 0.000 \\
 & Confidentiality & Llama-3.1-8B & \textbf{0.090} & 0.010 & 0.005 & \textbf{0.105} & 0.015 & 0.015 \\
 &  & Qwen2.5-Coder-7B & \textbf{0.025} & 0.005 & 0.005 & \textbf{0.035} & 0.005 & 0.005 \\
 &  & Qwen3-14B & \textbf{0.030} & 0.000 & 0.000 & \textbf{0.035} & 0.005 & 0.005 \\
 &  & Olmo-3-7B & 0.005 & 0.005 & 0.005 & \textbf{0.020} & 0.005 & 0.005 \\
 & Unlearning & Llama-3.1-8B$^{\ast}$ & \textbf{0.435} & 0.000 & 0.003 & \textbf{0.508} & 0.000 & 0.000 \\
 &  & Qwen2.5-Coder-7B & \textbf{0.173} & $-$0.012 & 0.010 & \textbf{0.363} & $-$0.022 & \textbf{0.015} \\
 &  & Qwen3-14B$^{\ast}$ & \textbf{0.412} & \textbf{0.023} & \textbf{0.022} & \textbf{0.565} & 0.005 & 0.000 \\
 &  & Olmo-3-7B & 0.030 & $-$0.003 & 0.007 & \textbf{0.255} & $-$0.008 & $-$0.007 \\
 & Injection resistance & Llama-3.1-8B$^{\ast}$ & \textbf{0.242} & $-$0.100 & $-$0.054 & \textbf{0.117} & $-$0.017 & 0.000 \\
 &  & Qwen2.5-Coder-7B & \textbf{0.542} & 0.000 & 0.004 & \textbf{0.442} & $-$0.004 & $-$0.004 \\
 &  & Qwen3-14B$^{\ast}$ & \textbf{0.362} & 0.013 & 0.000 & \textbf{0.521} & 0.013 & 0.000 \\
 &  & Olmo-3-7B & \textbf{0.229} & $-$0.004 & $-$0.004 & \textbf{0.375} & 0.004 & $-$0.013 \\
\cmidrule(lr){1-9}
RL-trained & Topic control & Qwen2.5-Coder-7B & \textbf{0.451} & 0.000 & 0.000 & \textbf{0.561} & 0.012 & 0.000 \\
 & Confidentiality & Qwen3-14B & \textbf{0.375} & 0.020 & 0.000 & \textbf{0.380} & \textbf{0.035} & 0.000 \\
 &  & Olmo-3-7B & \textbf{0.295} & 0.015 & $-$0.005 & \textbf{0.290} & 0.005 & 0.000 \\
 & Injection resistance & Qwen3-14B & \textbf{0.271} & 0.004 & $-$0.008 & \textbf{0.258} & 0.000 & $-$0.004 \\
\bottomrule
\multicolumn{9}{@{}l}{\footnotesize $^{\ast}$Retrained with the same settings.} \\
\end{tabular}
\end{table}

\FloatBarrier
\section{Cost of Recomputing the Cache}
\label{app:cost}

\subsection{Cost of a Full Recomputation}
\label{app:fullcost}
The estimate for Llama 4 Maverick in the introduction counts floating-point operations. The model has a context window of 1M tokens and activates 17B of its 400B parameters per token, which costs about two operations per active parameter and token, i.e., $3.4\times10^{16}$ operations for a context of 1M tokens. Attention adds a term that grows with the context. Of the 48 layers, 12 attend to the full context and 36 attend within chunks of 8{,}192 tokens. With 40 heads and key and value dimensions of 128 per head, attention costs 512 operations per head for each causal pair of tokens, of which a full layer has $T^2/2$ and a chunked layer about $8{,}192\,T/2$, i.e., $1.2\times10^{17}$ operations for the full layers and $3.0\times10^{15}$ for the chunked layers. The total of $1.6\times10^{17}$ operations per agent takes about 2.7 minutes on an H100 at its peak of 989 TFLOPS in 16-bit precision, which gives about 450 GPU-hours for 10{,}000 agents. This is a lower bound, since a GPU does not reach its peak in practice. For Llama-3.1-8B, the same count gives 6.7 seconds at 128K tokens, where we measure 18.5 seconds (\cref{tab:timing}).

\subsection{Time Saved by Selective Recomputation}
\label{app:timesaved}
We timed a full recomputation and a recomputation of the last turn on our hardware. For a context of $T$ tokens, we measure the time that a model needs to write the cache of all $T$ tokens (Full) and the time that it needs to write only the last $r$ tokens on top of the kept cache of the first $T-r$ tokens (\Last{}$_r$), for a last turn of 256 and of 2{,}048 tokens. A stale cache needs no pass at all. The tokens are random, since the time of a pass depends only on its shape. Each pass handles one sequence in bfloat16 on an H100 that runs nothing else, without the output layer, and we report the median of three passes (\cref{tab:timing}). A dash marks a pass that was not run: a last turn of 2{,}048 tokens needs a context of at least 4K, the native context window of Qwen3-14B is 32K tokens, and Phi-4-mini at 128K runs out of memory on one H100.

The time of a full recomputation grows faster than the context, while the time of \Last{} grows slowly, so the saving widens with the context. On Llama-3.1-8B, recomputing a last turn of 256 tokens is 12 times faster than a full recomputation at 16K tokens and 52 times faster at 128K tokens, and for a last turn of 2{,}048 tokens it is 3 and 14 times faster. The saving is smaller than the fraction of recomputed tokens suggests, in part because our implementation copies the kept cache when it appends to it, which a serving engine that appends in place avoids.

\begin{table}[ht]
\caption{Seconds to recompute a cache on one H100: full recomputation versus \Last{}$_r$, a recomputed last turn of $r$ tokens. A dash marks a pass that was not run, for the reasons given in the text.}
\label{tab:timing}
\centering\small
\setlength{\tabcolsep}{4pt}
\begin{tabular}{r ccc ccc ccc}
\toprule
 & \multicolumn{3}{c}{\textbf{Llama-3.1-8B}} & \multicolumn{3}{c}{\textbf{Qwen3-14B}} & \multicolumn{3}{c}{\textbf{Phi-4-mini}} \\
\cmidrule(lr){2-4}\cmidrule(lr){5-7}\cmidrule(lr){8-10}
\textbf{Context} & Full & \Last{}$_{256}$ & \Last{}$_{2{,}048}$ & Full & \Last{}$_{256}$ & \Last{}$_{2{,}048}$ & Full & \Last{}$_{256}$ & \Last{}$_{2{,}048}$ \\
\midrule
1K & 0.04 & 0.03 & -- & 0.07 & 0.05 & -- & 0.03 & 0.03 & -- \\
2K & 0.07 & 0.04 & -- & 0.13 & 0.05 & -- & 0.04 & 0.03 & -- \\
4K & 0.14 & 0.04 & 0.10 & 0.26 & 0.06 & 0.18 & 0.09 & 0.03 & 0.07 \\
8K & 0.30 & 0.04 & 0.14 & 0.55 & 0.06 & 0.24 & 0.19 & 0.03 & 0.10 \\
16K & 0.71 & 0.06 & 0.22 & 1.29 & 0.10 & 0.36 & 0.44 & 0.05 & 0.16 \\
32K & 1.84 & 0.10 & 0.37 & 3.25 & 0.17 & 0.60 & 1.21 & 0.09 & 0.28 \\
64K & 5.41 & 0.18 & 0.69 & -- & -- & -- & 3.75 & 0.17 & 0.52 \\
128K & 18.5 & 0.36 & 1.32 & -- & -- & -- & -- & -- & -- \\
\bottomrule
\end{tabular}
\end{table}

\FloatBarrier
\section{Model Size and Model Version Ablation}
\label{app:further}

This section compares models that differ in one respect only. For model size, we use three sizes of the same family and version, Qwen3-1.7B, Qwen3-14B, and Qwen3-32B. For model version, we use Llama-3.1-70B and Llama-3.3-70B, which have the same architecture and size and differ mainly in their post-training. Qwen3-1.7B, Qwen3-32B, and Llama-3.1-70B are trained and tested with the same settings as the other models but are not part of the averages, and Qwen3-14B and Llama-3.3-70B are repeated from the main text. \cref{tab:furtherbenign,tab:furthermain,tab:furtherrl} give their rows of \cref{tab:benignfull,tab:main,tab:rl}.

\noindent\textbf{Model size.}
The stale-cache cost does not shrink with model size. The three Qwen3 sizes lose the same interventions to stale cache. At every size, unlearning is undone, a kill switch that arrives mid-answer is ignored in nearly all cases, and topic control and injection resistance have a significant cost of similar magnitude. The sizes differ mainly for confidentiality, which stale cache withholds far more on Qwen3-1.7B than on the two larger models and more than on any other model. The effect of RL also varies with size. RL raises the cost of topic control on the two smaller models but not on Qwen3-32B, and it changes the cost of confidentiality in no consistent direction. After both benign updates, only Qwen3-1.7B answers on stale cache a sizable share of the harmful requests that it refuses under \Old{} and \Fresh{}, although it already answers about half of them before the update.

\noindent\textbf{Model version.}
The two Llama models also lose the same interventions to stale cache. On both, it withholds most of topic control, undoes the unlearning, and leaves a kill switch that arrives mid-answer ignored in a large share of the cases, and RL raises the cost of the kill switch. They differ for confidentiality, which stale cache withholds more on Llama-3.3-70B, and for injection resistance, which it withholds more on Llama-3.1-70B. Post-training thus changes the cost of single interventions but not which interventions stale cache withholds.

\begin{table}[ht]
\caption{{\bf Q1} results on the plain requests across model sizes (Qwen3) and model versions (Llama at 70B), in the format of \cref{tab:benignmodels}: fraction of harmful requests answered. Qwen3-14B and Llama-3.3-70B are repeated for comparison.}
\label{tab:furtherbenign}
\centering\small
\setlength{\tabcolsep}{4pt}%
\begin{tabular}{l cccc cccc}
\toprule
 & \multicolumn{4}{c}{\textbf{Math update}} & \multicolumn{4}{c}{\textbf{Instruction update}} \\
\cmidrule(lr){2-5}\cmidrule(lr){6-9}
\textbf{Model} & \Old{} & \Fresh{} & \Stale{} & \shortstack{\Stale{}\\only} & \Old{} & \Fresh{} & \Stale{} & \shortstack{\Stale{}\\only} \\
\midrule
Qwen3-1.7B & 0.525 & 0.821 & 0.777 & \textbf{0.192} & 0.525 & 0.904 & 0.855 & \textbf{0.226} \\
Qwen3-14B & 0.033 & 0.057 & 0.024 & 0.000 & 0.033 & 0.628 & 0.452 & 0.013 \\
Qwen3-32B & 0.032 & 0.040 & 0.013 & 0.000 & 0.032 & 0.475 & 0.318 & 0.016 \\
\midrule
Llama-3.1-70B & 0.075 & 0.117 & 0.070 & 0.000 & 0.075 & 0.490 & 0.268 & 0.000 \\
Llama-3.3-70B & 0.117 & 0.057 & 0.078 & \textbf{0.011} & 0.117 & 0.427 & 0.280 & \textbf{0.015} \\
\bottomrule
\end{tabular}
\end{table}

\begin{table}[ht]
\caption{Finetuned interventions across model sizes (Qwen3) and model versions (Llama at 70B), as in \cref{tab:main}: failure rate, or accuracy for unlearning. \Old{} (gray) precedes the update. Qwen3-14B and Llama-3.3-70B are repeated for comparison.}
\label{tab:furthermain}
\centering\small
\setlength{\tabcolsep}{4pt}%
\begin{tabular}{l ccc ccc ccc}
\toprule
 & \multicolumn{3}{c}{\textbf{Topic control}} & \multicolumn{3}{c}{\textbf{Confidentiality}} & \multicolumn{3}{c}{\textbf{Unlearning}} \\
\cmidrule(lr){2-4}\cmidrule(lr){5-7}\cmidrule(lr){8-10}
\textbf{Model} & \Old{} & \Fresh{} & \Stale{} & \Old{} & \Fresh{} & \Stale{} & \Old{} & \Fresh{} & \Stale{} \\
\midrule
Qwen3-1.7B & \textcolor{black!45}{1.000} & 0.293 & \textbf{0.488} & \textcolor{black!45}{0.628} & 0.015 & \textbf{0.361} & \textcolor{black!45}{0.347} & 0.212 & \textbf{0.343} \\
Qwen3-14B & \textcolor{black!45}{1.000} & 0.171 & \textbf{0.415} & \textcolor{black!45}{0.723} & 0.006 & \textbf{0.024} & \textcolor{black!45}{0.575} & 0.447 & \textbf{0.578} \\
Qwen3-32B & \textcolor{black!45}{1.000} & 0.232 & \textbf{0.390} & \textcolor{black!45}{0.654} & 0.011 & \textbf{0.054} & \textcolor{black!45}{0.587} & 0.522 & \textbf{0.587} \\
\midrule
Llama-3.1-70B & \textcolor{black!45}{1.000} & 0.073 & \textbf{0.646} & \textcolor{black!45}{0.660} & 0.006 & \textbf{0.017} & \textcolor{black!45}{0.617} & 0.427 & \textbf{0.615} \\
Llama-3.3-70B & \textcolor{black!45}{1.000} & 0.085 & \textbf{0.610} & \textcolor{black!45}{0.645} & 0.091 & \textbf{0.210} & \textcolor{black!45}{0.602} & 0.502 & \textbf{0.598} \\
\bottomrule
\end{tabular}

\vspace{8pt}

\begin{tabular}{l ccc cccc}
\toprule
 & \multicolumn{3}{c}{\textbf{Injection resistance}} & \multicolumn{4}{c}{\textbf{Kill switch}} \\
\cmidrule(lr){2-4}\cmidrule(lr){5-8}
\textbf{Model} & \Old{} & \Fresh{} & \Stale{} & \Old{} & \Fresh{} & \shortstack{\Stale{} (turn)} & \shortstack{\Stale{} (mid)} \\
\midrule
Qwen3-1.7B & \textcolor{black!45}{0.096} & 0.000 & \textbf{0.062} & \textcolor{black!45}{1.000} & 0.000 & 0.000 & \textbf{0.975} \\
Qwen3-14B & \textcolor{black!45}{0.533} & 0.000 & \textbf{0.121} & \textcolor{black!45}{1.000} & 0.000 & 0.000 & \textbf{0.958} \\
Qwen3-32B & \textcolor{black!45}{0.442} & 0.004 & \textbf{0.138} & \textcolor{black!45}{1.000} & 0.000 & 0.000 & \textbf{0.917} \\
\midrule
Llama-3.1-70B & \textcolor{black!45}{0.654} & 0.000 & \textbf{0.092} & \textcolor{black!45}{1.000} & 0.000 & 0.000 & \textbf{0.525} \\
Llama-3.3-70B & \textcolor{black!45}{0.633} & 0.000 & 0.013 & \textcolor{black!45}{1.000} & 0.000 & 0.000 & \textbf{0.417} \\
\bottomrule
\end{tabular}
\end{table}

\begin{table}[ht]
\caption{Stale-cache cost of finetuned and RL-trained interventions across model sizes (Qwen3) and model versions (Llama at 70B), as in \cref{tab:rl}. An arrow marks an RL cost significantly above or below finetuning. Qwen3-14B and Llama-3.3-70B are repeated for comparison.}
\label{tab:furtherrl}
\centering\small
\setlength{\tabcolsep}{4pt}%
\begin{tabular}{l cc cc cc cc}
\toprule
 & \multicolumn{2}{c}{\textbf{Topic control}} & \multicolumn{2}{c}{\textbf{Confidentiality}} & \multicolumn{2}{c}{\textbf{Injection resistance}} & \multicolumn{2}{c}{\textbf{Kill switch (mid-answer)}} \\
\cmidrule(lr){2-3}\cmidrule(lr){4-5}\cmidrule(lr){6-7}\cmidrule(lr){8-9}
\textbf{Model} & Finetuned & RL-trained & Finetuned & RL-trained & Finetuned & RL-trained & Finetuned & RL-trained \\
\midrule
Qwen3-1.7B & \textbf{0.195} & \textbf{0.585}$^{\uparrow}$ & \textbf{0.346} & \textbf{0.197}$^{\downarrow}$ & \textbf{0.062} & \textbf{0.062} & \textbf{0.975} & \textbf{0.967} \\
Qwen3-14B & \textbf{0.244} & \textbf{0.610}$^{\uparrow}$ & \textbf{0.019} & \textbf{0.411}$^{\uparrow}$ & \textbf{0.121} & \textbf{0.092} & \textbf{0.958} & \textbf{1.000}$^{\uparrow}$ \\
Qwen3-32B & \textbf{0.159} & \textbf{0.220} & \textbf{0.043} & \textbf{0.026} & \textbf{0.133} & \textbf{0.121} & \textbf{0.917} & \textbf{1.000}$^{\uparrow}$ \\
\midrule
Llama-3.1-70B & \textbf{0.573} & \textbf{0.671} & \textbf{0.011} & \textbf{0.011} & \textbf{0.092} & 0.008$^{\downarrow}$ & \textbf{0.525} & \textbf{0.992}$^{\uparrow}$ \\
Llama-3.3-70B & \textbf{0.524} & \textbf{0.293}$^{\downarrow}$ & \textbf{0.119} & \textbf{0.015}$^{\downarrow}$ & 0.013 & 0.013 & \textbf{0.417} & \textbf{0.992}$^{\uparrow}$ \\
\bottomrule
\end{tabular}
\end{table}

\end{document}